\documentclass[10pt,twocolumn,letterpaper]{article}

\usepackage[pagenumbers]{cvpr}

\usepackage[T1]{fontenc}
\usepackage{booktabs,graphicx,pifont}
\newcommand{\cmark}{\ding{51}}
\newcommand{\xmark}{\ding{55}}
\usepackage{placeins}

\definecolor{cvprblue}{rgb}{0.21,0.49,0.74}
\usepackage[pagebackref,breaklinks,colorlinks,allcolors=cvprblue]{hyperref}

\title{RoboLINE: Learning Interaction-Aware Navigation \\from Egocentric Human Videos}

\author{Mingfei Chen\textsuperscript{1,2}\thanks{Work done during an internship at NVIDIA.} \quad Amrita Mazumdar\textsuperscript{2} \quad Elie Aljalbout\textsuperscript{2} \quad Alperen Degirmenci\textsuperscript{2}\\[0.15em]
Shengze Wang\textsuperscript{2} \quad Claudia D'Arpino\textsuperscript{2} \quad Christian Jacobsen\textsuperscript{2} \quad Yashraj Narang\textsuperscript{2}\\[0.15em]
Eli Shlizerman\textsuperscript{1} \quad Shalini De Mello\textsuperscript{2} \quad Koki Nagano\textsuperscript{2}\\[0.55em]
\textsuperscript{1}University of Washington \qquad \textsuperscript{2}NVIDIA\\[0.35em]
{\normalsize \href{https://research.nvidia.com/labs/amri/projects/RoboLINE/}{\texttt{project website}}}
}

\makeatletter
\g@addto@macro\@maketitle{%
    \noindent\begin{minipage}{\textwidth}
    \centering
    \includegraphics[width=\textwidth]{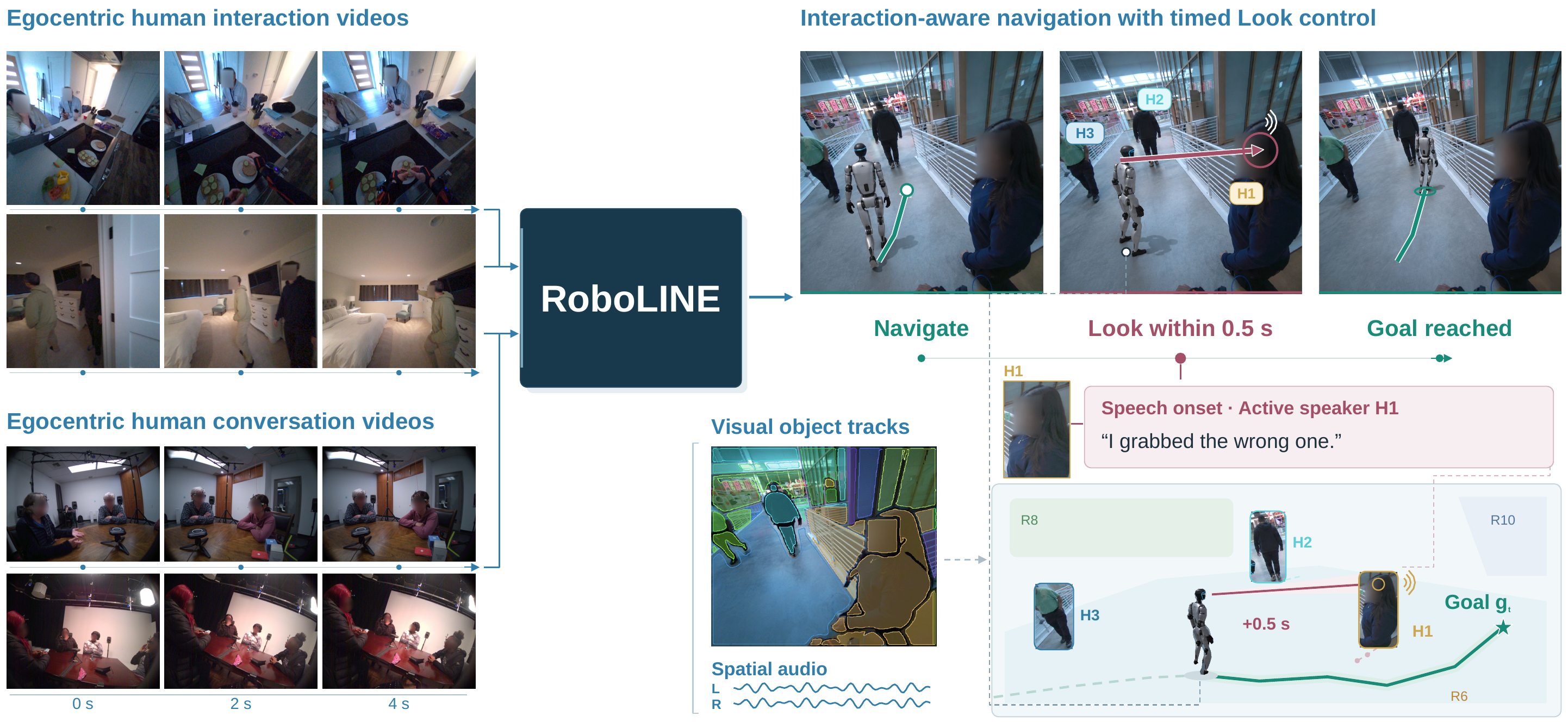}
    \captionof{figure}{\textbf{RoboLINE}: \textbf{L}earning \textbf{I}nteraction-aware \textbf{N}avigation from \textbf{E}gocentric Human Videos. Because realistic multi-person interaction involves complex multimodal dynamics that are difficult to simulate, \emph{RoboLINE} uses imitation learning on human interaction and conversation videos (\emph{left}) to coordinate goal-directed navigation with timely conversational attention. Grounded in visual tracks, spatial audio, and speech (\emph{bottom}), our model infers whom to face and when to respond independently of the destination, enabling a robot to promptly orient toward an active speaker while navigating safely to its goal (\emph{right}).}
    \label{fig:teaser}
    \end{minipage}\par\vspace{1em}
}
\makeatother

\begin{document}
\maketitle
\begin{abstract}
For general-purpose and humanoid robots to be useful in human-centric worlds (e.g., homes, clinics, and offices), they must be able to navigate safely in dynamic, multi-person environments and interact with people during an ongoing task. While existing works study social navigation or conversational interaction in isolation, we address both together and formulate this fundamental capability as \emph{interaction-aware navigation}, pursuing a destination while orienting toward live speakers within a natural reaction window even when the speaker is independent of the destination. We present \emph{RoboLINE}, the first multimodal framework for learning this task. Learning this capability presents three key challenges: (1) multi-person audiovisual dynamics are hard to simulate, motivating learning from egocentric multi-human videos; (2) raw human demonstrations entangle orientation changes due to navigation with spontaneous head turns; and (3) human--robot differences in physical and safety constraints prevent naive retargeting from humans to robots. \emph{RoboLINE} addresses these challenges by grounding 3D entity-aware visual perception with spatial audio to forecast gaze toward active speakers as timed \emph{Look controls}, decoupling speaker orientation from navigation, and adapting learned human motion into safe humanoid actions via real-to-sim reinforcement learning and retargeting. Across unseen and zero-shot scenes, \emph{RoboLINE} achieves state-of-the-art collision-free arrival, path efficiency, and timely orientation toward active speakers, streaming $10$\,FPS perception with $<100$\,ms gaze forecasting and $0.45$\,s per $2$\,s action chunk on a single GPU.
\end{abstract}

\section{Introduction}
\label{sec:intro}

While robotics research has made rapid strides in isolated, instruction-based tasks such as object manipulation and locomotion, successful deployment of general-purpose and humanoid robots in human-centric worlds (e.g., homes, clinics, and offices) requires new advancements in human--robot interaction (HRI)~\citep{goodrich2007hri,francis2025principles}. Operating in these shared spaces requires robots to navigate safely amid dynamic multi-person activity, coordinating whom to engage with, where to direct their attention, and when to respond while maintaining successful goal completion. In this work, we model this fundamental capability as \emph{interaction-aware navigation}, in which a robot pursues a navigation goal while orienting toward an intended interaction partner that may be independent of its destination (Fig.~\ref{fig:teaser}). Crucially, live interaction is time-sensitive: the robot must orient toward the partner within a natural reaction window; responding too late misses the interaction, whereas turning abruptly can disrupt safe navigation.

Recent vision-language-action (VLA) and world-action models (WAMs) advance instruction following and visual dynamics modeling for manipulation and navigation~\citep{du2023unipi,zhu2025uwm,ye2026dreamzero,kim2026cosmospolicy,liu2026oawam,Hirose2026AsyncVLAAA,shen2026worldactionmodels}, yet they do not address live HRI in dynamic multi-person scenes. Likewise, while frontier multimodal models (e.g.,~\citep{openai2026gpt6astra}) offer high-level scene reasoning, streaming continuous spatial audio and visual dynamics to the cloud incurs prohibitive latency and compute cost for responsive onboard robot control~\citep{Hirose2026AsyncVLAAA}. Meanwhile, existing navigation policies largely treat surrounding people as bystanders to pass around safely~\citep{falcon,zhang2025socialnav,huang2026grace,flowpilot,Raj2023RethinkingSR,Han2024DRMPCDR} or use sound, dialogue, or voice commands primarily to specify where to go~\citep{Chen2020SemanticAN,semantic_avnav,Liu2023CAVENAE,Yoon2026TeachingRLlikedogs}. In shared spaces, however, not everyone is a bystander: a robot must identify who is actively engaging with it and orient toward them while walking toward a different destination. On the opposite spectrum, works on conversational attention and robot gaze~\citep{Ryan_2023_CVPR,Jia_2024_CVPR,heo25_interspeech,nagano2026dyaplex,Jahangard_2024_CVPR,head_body_coordination,robot_group_coorinate,He_gaze_nav_2023,hu2026eyerobotlearningexpressive} either do not address goal-directed navigation or do not jointly model navigation and head orientation control. In this work, we recognize the need to jointly coordinate goal-directed motion and speaker-directed orientation from live spatial audiovisual cues, and address both together for the first time.

\begin{figure*}[!t]
    \centering
    \includegraphics[width=0.99\textwidth]{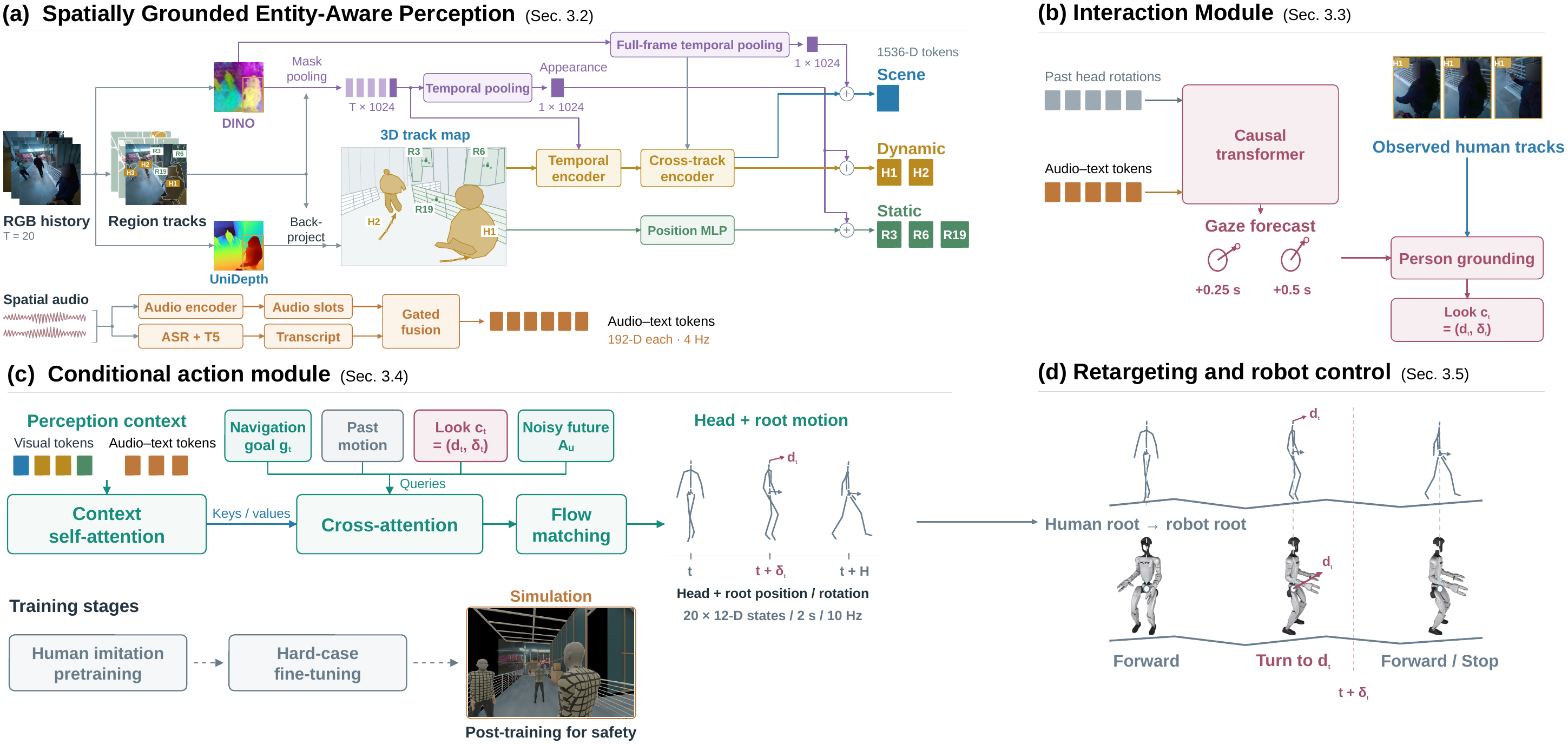}
    \caption{\textbf{Framework overview.} RoboLINE consists of \textbf{(a) spatially grounded entity-aware perception} encoding egocentric video and spatial audio into 3D visual and audio entity tokens; \textbf{(b) an interaction module} identifying active speakers and forecasting target gaze as timed Look controls; \textbf{(c) a conditional action module} generating future root--head trajectories via human-video imitation and real-to-sim post-training (Sec.~\ref{sec:method_posttraining}); and \textbf{(d) retargeting and robot control} mapping predicted motions and Look controls to robot actions.}
    \label{fig:architecture}
\end{figure*}

We present \emph{RoboLINE}, the first multimodal framework that learns interaction-aware navigation from egocentric multi-human videos (Fig.~\ref{fig:teaser}). Given egocentric video, spatial audio, and a navigation goal, \emph{RoboLINE} integrates spatially-grounded entity-aware perception (tracking persistent 3D states of objects and humans, and localizing active sound sources), an interaction module, and a conditional flow-matching action module that predicts future root and head motion (Fig.~\ref{fig:architecture}) to overcome three key challenges:
1) \textbf{Realistic interaction simulation at scale.} While robot navigation is typically learned via reinforcement learning in simulation~\citep{Wijmans2019DDPPOLN,falcon,hu2026navthinkeractionconditionedworldmodels}, faithfully simulating the coupled motion, spatial audio, and unstructured multi-person interactions of everyday scenes is difficult, motivating imitation learning directly from in-the-wild egocentric audiovisual recordings.
2) \textbf{Fluidly balancing navigation and interaction.} Raw human demonstrations entangle orientation changes due to navigation with spontaneous head turns, making it difficult to learn whether a turn is for navigation versus whom to face. We decouple these via our interaction module, which identifies active speakers and forecasts gaze as timed \emph{Look controls} (a target viewing direction and response deadline; Fig.~\ref{fig:architecture}(a,b)) that condition the action module alongside perception tokens and the navigation goal (Fig.~\ref{fig:architecture}(c)).
3) \textbf{Bridging the human--robot embodiment gap.} Humans and robots differ in physical, mechanical, and safety constraints, causing spatiotemporal misalignments that require preserving interaction targets and reaction timing during transfer; we bridge this gap through a multi-stage pipeline of imitation pretraining, hard-sample fine-tuning, and real-to-sim reinforcement learning post-training, coupled with intent-based retargeting into humanoid robot actions (Fig.~\ref{fig:architecture}(d)).
Our main contributions are:
\begin{itemize}
    \item To the best of our knowledge, we are the first to formulate and address \emph{interaction-aware navigation}, where a robot pursues an independent destination while orienting toward live speakers within a natural reaction window.
    \item We propose \emph{RoboLINE}, the first multimodal framework to learn this task from in-the-wild human videos by decoupling speaker orientation from navigation via timed \emph{Look controls} and adapting human motion to robots.
    \item We build comprehensive benchmarks for Look-controlled and audio-driven navigation, active speaker and gaze forecasting, and zero-shot generalization.
    \item \emph{RoboLINE} achieves state-of-the-art collision-free arrival, path efficiency, and speaker orientation, with $10$\,FPS perception, $<100$\,ms gaze forecasting, and $0.45$\,s per $2$\,s action chunk on a single GPU.
\end{itemize}

\section{Related Work}
\label{sec:related_works}
\noindent\textbf{Social navigation.}
Classical planners route through traversable space~\citep{astar,fmm} or predicted human occupancy~\citep{zhang2025socialnav}, while learned policies~\citep{falcon,Hirose2023SACSoNSA,proximityaware,hu2026navthinkeractionconditionedworldmodels} use collision-risk cues, interaction data, and motion forecasting for safe navigation~\citep{francis2025principles}. Generative policies use flow matching~\citep{Gode2024FlowNavCF} to align with human preferences and group spaces~\citep{flowpilot,Chen2025SocialNavTH,huang2026grace}, while other works model social-group relations~\citep{Luo2024GSONAG,Payandeh2025Narrate2NavRV,Tsoi2026STARSFS}. Hybrid systems pair learned policies or costmaps with geometric recovery~\citep{PrezDArpino2020RobotNI,Raj2023RethinkingSR,Han2024DRMPCDR,Liao2026G2NavGA,Hirose2026AsyncVLAAA}, and interactive methods negotiate passage~\citep{Wen2024SociallyAwareRN,bejarano2026pad} or ask for directions~\citep{sacco2026commnav}. Unlike prior ``interaction-aware navigation'' on crowd coupling~\citep{Mavrogiannis2023CoreCO} or mobile-manipulation docking~\citep{wu2025moto}, we coordinate collision-free navigation with facing a live speaker in time.

\noindent\textbf{Learning robot actions from human videos.}
Prior work imitates navigation from synthetic egocentric depth~\citep{deVicente2021DeepSocNavSN}, while manipulation and hand-trajectory methods~\citep{Kareer2024EgoMimicSI,chen2025egoman} align egocentric demonstrations or link interaction intent to waypoint tokens. Using wearable egocentric capture~\citep{engel2023projectaria,ma2024nymeria,detone2026nymeriaplus}, recent methods model gaze saliency or head and camera rotation with navigation and manipulation~\citep{pan2025lookout,egocognav2026,yu2026gaze2nav,sun2026lime,xu2026hommi}, but target obstacle scanning or object inspection rather than conversation. Humanoid retargeting~\citep{he2024h2o,allshire2025videomimic,luo2026sonic} and whole-body frameworks~\citep{Wang2026HumanXTA,yang2026zerowbc,zhou2026dexroam} transfer human motion and scene context to robots, including close-range interaction and semantic contacts~\citep{maluleke2026socialhumanoidsociallyresponsive,shibata2026vlmguidedcontactretargetinggenerative}. World-action models~\citep{du2023unipi,bar2025navigation,zhu2025uwm,NEURIPS2025_f0552f14,ye2026dreamzero,kim2026cosmospolicy,yang2026wamnav,wang2026liftingembodiedworldmodels} further couple visual forecasting with action generation or planning. We learn root--head motion and conversational attention from egocentric videos conditioned on scene context, a waypoint, and timed Look control, and retarget them to robots.

\noindent\textbf{Audiovisual perception and gaze orientation for interaction.}
Object-centric representations track identities and trajectories in dynamic scenes~\citep{liu2026oawam,Zheng_2026_CVPR}. Audiovisual methods fuse visual, semantic, and audio cues for scene understanding~\citep{NEURIPS2025_ac895e51,chen2026scenebind}, active-speaker and conversational attention modeling~\citep{roth2020ava,donley2021easycom,grauman2022ego4d,Jiang_2022_CVPR,Ryan_2023_CVPR,Jia_2024_CVPR}, and gaze or behavior anticipation~\citep{lai2024listen,yun2024spherical}, or use binaural or microphone-array signals to reach sound sources~\citep{Chen2020SemanticAN,Younes2021CatchMI,semantic_avnav,Zhura2026AcousticDiffusionSC}. Other works guide navigation via dialogue, voice commands, and gestures~\citep{Liu2023CAVENAE,Sun2024TrustNavGPTMU,Wen2024SociallyAwareRN,Yoon2026TeachingRLlikedogs}, synchronize full-duplex speech and actions~\citep{defossez2024moshi,nagano2026dyaplex,zhang2026duplexsla,wang2026ellsa}, ground multimodal cues or commands into trajectories and demonstrations~\citep{Lai_2026,shrestha2025natsgld}, or steer generative policies online~\citep{Xie2026TextOpRI,Wu2026ADAPTAD,Kao2026FlowCS}. Prior robot gaze studies coordinate path-looking, human-glancing, and speaker orientation~\citep{shiomi2010larger,head_body_coordination,robot_group_coorinate,lathuiliere2019neural,He_gaze_nav_2023,ding2024imitation,hu2026eyerobotlearningexpressive}, but rely on stationary platforms, rule-based scheduling, or isolated head and base planners rather than learning coordinated navigation and deadline-bound speaker orientation. Instead, we link 3D tracks with spatial audio to forecast active speakers and target gaze as timed Look controls.
\section{Method}
\label{sec:method}

\subsection{Formulation and Overview}
\label{sec:method_overview}
We propose a framework for coordinating goal-directed navigation and head orientation during human--robot interaction in dynamic environments. Given egocentric video $\mathbf{V}_t$, spatial audio $\mathbf{S}_t$, past motion states $\mathbf{A}_{t-T+1:t}$ over observation horizon $T$, and a navigation goal $\mathbf{g}_t$, our model predicts a future motion chunk over horizon $H$:
\begin{equation}
\begin{aligned}
\hat{\mathbf{A}}_{t+1:t+H} &= f_{\theta}(\mathbf{V}_t, \mathbf{S}_t, \mathbf{A}_{t-T+1:t}, \mathbf{g}_t), \\
\mathbf{A}_{\tau} &= [\mathbf{p}^{r}_{\tau}; \boldsymbol{\omega}^{r}_{\tau}; \mathbf{p}^{h}_{\tau}; \boldsymbol{\omega}^{h}_{\tau}] \in \mathbb{R}^{12},
\end{aligned}
\label{eq:problem_formulation}
\end{equation}
where each state $\mathbf{A}_{\tau}$ comprises the 3D positions $\mathbf{p}^{r}_{\tau}, \mathbf{p}^{h}_{\tau} \in \mathbb{R}^3$ and rotation vectors $\boldsymbol{\omega}^{r}_{\tau}, \boldsymbol{\omega}^{h}_{\tau} \in \mathbb{R}^3$ of the root and head in the current head frame $\mathcal{F}_t = (\mathbf{p}^{h}_{t}, \boldsymbol{\omega}^{h}_{t})$.

As illustrated in Fig.~\ref{fig:architecture}, our framework integrates three core modules: (1) a \textbf{spatially grounded entity-aware perception module} (Sec.~\ref{sec:method_perception}; Fig.~\ref{fig:architecture}(a)) that encodes $\mathbf{V}_t$ and $\mathbf{S}_t$ into 3D-grounded visual and audio entity tokens in $\mathcal{F}_t$, (2) an \textbf{interaction module} (Sec.~\ref{sec:method_interaction}; Fig.~\ref{fig:architecture}(b)), learned from human conversations, that identifies active speakers and forecasts target gaze orientations as timed \emph{Look controls} $\mathbf{c}_t = (\mathbf{d}_t, \delta_t)$ (a target viewing direction $\mathbf{d}_t$ and response deadline $\delta_t$), and (3) a \textbf{conditional action module} (Sec.~\ref{sec:method_action}; Fig.~\ref{fig:architecture}(c)) that generates future motion chunks $\hat{\mathbf{A}}_{t+1:t+H}$ from the navigation goal $\mathbf{g}_t$, $\mathbf{c}_t$, and perception tokens. We conduct imitation learning on egocentric human videos, post-train via reinforcement learning in real-to-sim environments (Sec.~\ref{sec:method_posttraining}; Fig.~\ref{fig:architecture}(c)), and retarget the motions for robot execution (Sec.~\ref{sec:method_control}; Fig.~\ref{fig:architecture}(d)).

\subsection{Spatially Grounded Entity-Aware Perception}
\label{sec:method_perception}
Safe interaction-aware navigation requires awareness of persistent 3D entities such as obstacles and humans, as well as interaction events, to identify navigable paths and when and whom to engage with. Our perception module therefore encodes the ego-person's observed audiovisual history into spatially grounded, entity-aware tokens in $\mathcal{F}_t$ (Fig.~\ref{fig:architecture}(a)), capturing where entities are, how they move, what they look like, and who is speaking.

\noindent\textbf{Visual representation.}
Our visual tokenizer encodes the past $T=20$ RGB frames of $\mathbf{V}_t$ (up to time $t$ at $10$\,Hz) into up to $K=50$ object-track tokens (dynamic and static tokens, including humans) and one global scene token in $\mathcal{F}_t$.
Across the $T$ frames, we segment regions per frame with DirectSAM~\citep{directsam}, link them via greedy 2D box IoU (\emph{Region tracks}, Fig.~\ref{fig:architecture}(a)), and merge segments covered by ByteTrack~\citep{zhang2022bytetrack} object detections, leaving remaining segments as static region tracks (\emph{R}). In each frame, we spatially pool $1{,}024$-D DINO~\citep{oquab2023dinov2} mask features per track for appearance and back-project 2D region centers with UniDepth~\citep{piccinelli2026unidepthv2} metric depth into $\mathcal{F}_t$ for the \emph{3D track map}.

Because static region tracks and non-moving categories (e.g., furniture) remain stationary, we group them as \emph{static clusters} and encode each track's 3D center across frames via a shared \emph{Position MLP} as its location token. For dynamic tracks (\emph{H}; humans and movable objects), a per-track causal temporal transformer (\emph{Temporal encoder}) followed by a cross-track transformer (\emph{Cross-track encoder}) encodes their location and appearance histories into spatial location tokens, supervised during training by an MLP decoder (with learned timestep embeddings) to reconstruct per-frame ground-truth position, velocity, and visibility. Each object token (\emph{Dynamic} and \emph{Static tokens}) concatenates its location token with appearance features temporally pooled over visible frames to identify and distinguish entities. For the \emph{scene token}, we pool full-frame DINO features across frames (\emph{Full-frame temporal pooling}) into a global appearance feature; a learned query added to this projected feature attends across all object tracks in the cross-track transformer and is concatenated with the global appearance feature.

\noindent\textbf{Spatial audio.}
We process the $10$\,s spatial audio history $\mathbf{S}_t$ at 4\,Hz using the SceneBind audio branch~\citep{chen2026scenebind}, which separates binaural audio into candidate sound-source slots encoding \emph{what} is heard (semantic embedding) and \emph{where} it comes from (3D azimuth, elevation, and distance embedding in $\mathcal{F}_t$). To adapt to different microphone settings of the egocentric capture device and multi-person conversations, we fine-tune its spatial branch on RL-R CHAT~\citep{rlr-chat} while freezing the semantic branch. During training, we match unordered sound slots to ground-truth active speakers' 3D locations via Hungarian matching. Binary cross-entropy supervises active speech and speaker role (wearer vs.\ external), while spatial regression localizes only external speakers' continuous directions and distances since wearer speech originates at the head center.

\subsection{Interaction Module}
\label{sec:method_interaction}
In multi-person interaction scenarios, speech cues who is engaging and gaze reflects where attention is directed, correlating spatially with active speakers. We therefore introduce a conversation-driven interaction module (Fig.~\ref{fig:architecture}(b)) to forecast gaze within a reaction window $0 < \delta_t \leq 0.5$\,s so the robot can turn toward the speaker in time. Specifically, trained on multi-person conversations from RL-R CHAT~\cite{rlr-chat}, our module takes the ego-person's $10$\,s head-rotation history, spatial audio slots from $\mathbf{S}_t$ (Sec.~\ref{sec:method_perception}), and visual human tracks to \emph{perceive} current active speakers and gaze, and \emph{forecast} target yaw--pitch $\mathbf{d}_t = [\psi_t, \phi_t]$ in $\mathcal{F}_t$ as timed \emph{Look controls} $\mathbf{c}_t = (\mathbf{d}_t, \delta_t)$.

Our interaction module operates in three stages: (1) \emph{Audio--text fusion (Fig.~\ref{fig:architecture}(a)):} At each 0.25\,s (4\,Hz) step, based on predicted speaker roles, we take the top-confidence external speech slot's azimuth--distance embedding and confidence (or a learned missing-external embedding if none is active), add a wearer-speech embedding when active, and fuse this audio token via a learned gate with prefix-causal Parakeet~\citep{parakeet} transcripts encoded by T5~\citep{T5} into 4\,Hz audio--text tokens capturing turn-taking cues. (2) \emph{Gaze forecast (Fig.~\ref{fig:architecture}(b)):} Combining these tokens with relative head rotations in $\mathcal{F}_t$, a causal temporal transformer processes the history with two learnable future queries ($+0.25$\,s, $+0.5$\,s) to reconstruct past gaze and forecast future gaze yaw and pitch, supervised by smooth-$L_1$ angular losses against ground-truth eye-gaze rays. (3) \emph{Person grounding:} To anchor continuous gaze forecasts onto people, we match the external speech slot's predicted azimuth and distance to the corresponding person track for active-speaker identification, and ground forecasted gaze onto observed person tracks via cross-attention to emit $\mathbf{c}_t$ (Figs.~\ref{fig:teaser} and \ref{fig:architecture}(b)).

\subsection{Conditional Action Module}
\label{sec:method_action}
The action module predicts the $2$\,s ($H=20$) future root--head motion chunk $\hat{\mathbf{A}}_{t+1:t+H}$ at 10\,Hz, coordinating reactive interaction orientation over the next 0.5\,s with safe navigation (Fig.~\ref{fig:architecture}(c)). We formulate this as a conditional flow model where queries from the noisy future chunk $\mathbf{A}_u$, past motion $\mathbf{A}_{t-T+1:t}$, the navigation goal $\mathbf{g}_t$, and up to two Look controls $\{\mathbf{c}_t=(\mathbf{d}_t, \delta_t)\}$ matching the 4\,Hz interaction forecasts in the 0.5\,s reactive window (Sec.~\ref{sec:method_interaction}) cross-attend to self-attended historical visual scene and object-track tokens and audio--text--pose context (Secs.~\ref{sec:method_perception} and \ref{sec:method_interaction}). Rather than conditioning on a full gaze trajectory that mostly follows the walking path, timed Look controls isolate key moments when the head turns to face a person and deviates from the navigation direction. At inference, the interaction module supplies $\mathbf{c}_t$ directly. During imitation learning, since human videos lack explicit goal and Look commands, we extract training conditions from the ground-truth future motion: the $2$\,s trajectory endpoint provides $\mathbf{g}_t$, and we extract up to two Look controls $\mathbf{c}_t$ from the first $0.5$\,s whenever the head faces an observed human track and deviates from the root by over $15^{\circ}$ (keeping the two temporally separated events with the largest head--root gaps).

Given a ground-truth future motion chunk $\mathbf{A}=\mathbf{A}_{t+1:t+H}$ and Gaussian noise $\boldsymbol{\epsilon}\sim\mathcal{N}(\mathbf{0},\mathbf{I})$, we interpolate $\mathbf{A}_u=(1-u)\mathbf{A}+u\boldsymbol{\epsilon}$ with $u\sim\mathcal{U}(0,1)$ and train the flow-matching velocity network $v_{\theta}$~\citep{Lipman2022FlowMF} to minimize
\begin{equation}
\mathcal{L}_{\mathrm{flow}}=
\mathbb{E}\!\left[\left\|v_{\theta}(\mathbf{A}_u,u;\mathcal{C}_t)
-(\boldsymbol{\epsilon}-\mathbf{A})\right\|_2^2\right],
\label{eq:action_flow}
\end{equation}
where $\mathcal{C}_t$ collects all conditioning inputs in $\mathcal{F}_t$. Auxiliary smooth-$L_1$ and cosine losses on the denoised estimate $\mathbf{A}_u-u v_{\theta}$ supervise the final root position and Look-timepoint head directions. We drop past motion at rate 0.3 during training. Finally, we fine-tune on collision-prone hard cases where straight-line motion to the ground-truth endpoint collides with obstacles or humans, improving obstacle avoidance around static and human obstacles.

\subsection{Intent-Based Retargeting and Robot Control}
\label{sec:method_control}
To bridge the embodiment gap between human motion predictions and execution on a robot without head degrees of freedom, such as the Unitree G1~\citep{unitree2024g1}, our controller retargets both the predicted trajectory $\hat{\mathbf{A}}_{t+1:t+H}$ and Look controls $\mathbf{c}_t = (\mathbf{d}_t, \delta_t)$ into discrete root actions (\emph{Forward}, \emph{Turn Left/Right} bounded by $0.25$\,rad per step, and \emph{Stop}; Fig.~\ref{fig:architecture}(d)) from the robot's realized pose at each action step. For navigation, the predicted root positions in $\hat{\mathbf{A}}_{t+1:t+H}$ define the planned path. Following hybrid social navigation approaches that combine learned behavior with geometric recovery~\citep{Raj2023RethinkingSR,Han2024DRMPCDR}, to handle boundary cases safely, we also compute a collision-free shortest path to the goal on the observed depth occupancy map via the Fast Marching Method (FMM)~\citep{fmm}, temporarily switching to this FMM route whenever the predicted target is obstructed or strays outside the safe corridor. Along this path, the controller tracks a forward look-ahead point, turning in place to align its heading before stepping.

When a Look control $\mathbf{c}_t$ is present and the policy's predicted head--root yaw gap at $t+\delta_t$ exceeds $0.25$\,rad, the controller reserves the latest steps needed before $t+\delta_t$ (at $0.25$\,rad/step) to turn in two stages: \emph{Acquire} (\emph{Turn to} $\mathbf{d}_t$, Fig.~\ref{fig:architecture}(d)), pausing translation to rotate the root toward $\mathbf{d}_t$; and \emph{Hold}, keeping that heading through $\delta_t$ before resuming (\emph{Forward / Stop}) along the Look-conditioned path $\hat{\mathbf{A}}_{t+1:t+H}$ (or a single-step turn if $\le 0.25$\,rad).

\subsection{Real-to-Sim Post-training for Safe Navigation}
\label{sec:method_posttraining}
Imitated human motion does not account for robot collision margins or discrete action control (e.g., pausing translation to turn in place under bounded step pace and turn-angle constraints). We therefore post-train the action module in reconstructed simulation environments to improve collision-free arrival under robot control.

\begin{figure*}[!t]
    \centering
    \includegraphics[width=1.0\textwidth]{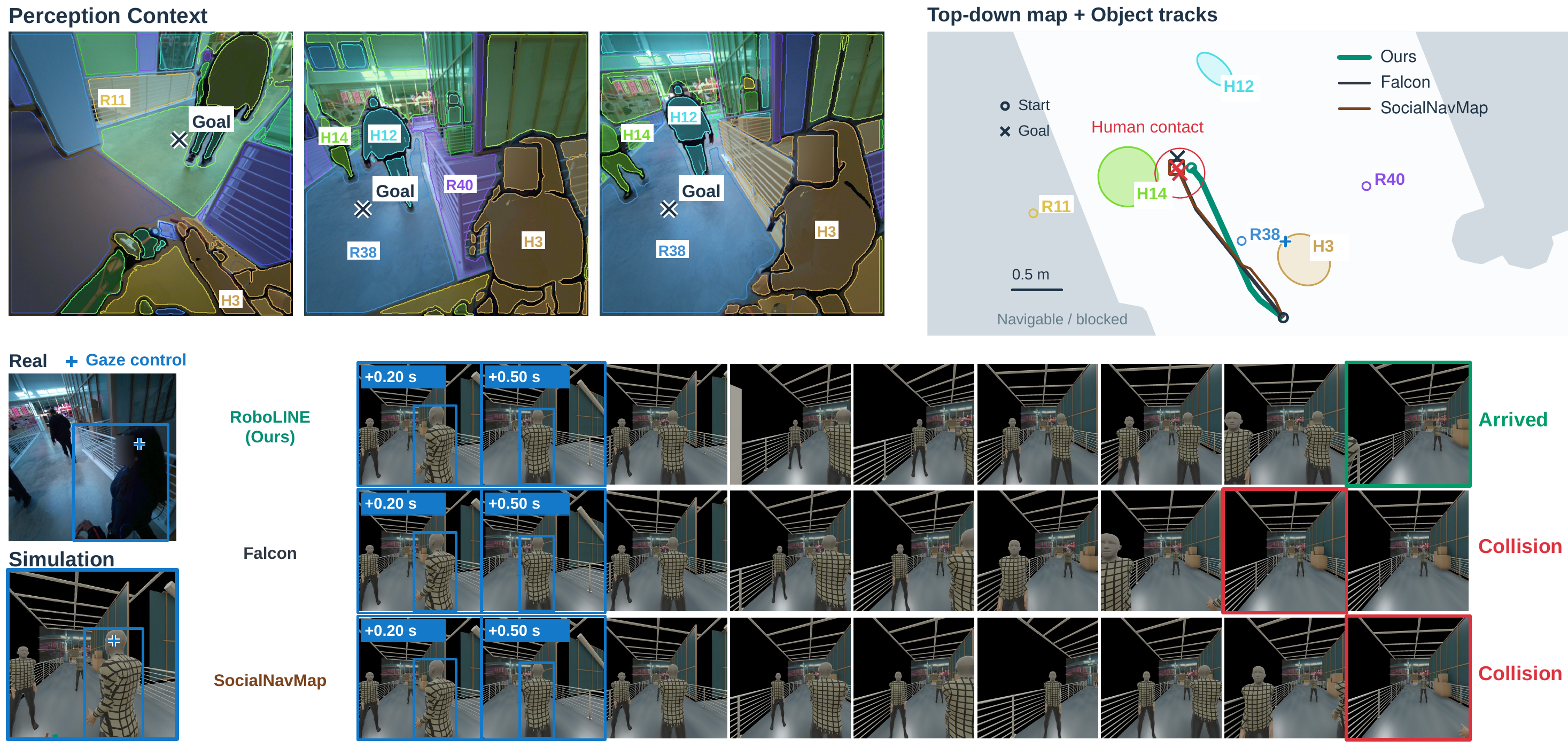}
    \vspace{-2mm}
    \caption{\textbf{Qualitative navigation on Nymeria Unseen.} Top: static region tracks (\emph{R}), dynamic tracks (\emph{H}), and top-down map with Look control and rollout trajectories. Bottom: rendered egocentric views including frames at $+0.2$\,s and $+0.5$\,s ($10$\,Hz frames for $+0.25$\,s/$+0.5$\,s Look deadlines). \emph{Falcon} and \emph{SocialNav-Map} collide with the left person, while \emph{Ours} routes around them safely.}
\label{fig:qualitative_interaction_control_2}
\end{figure*}

\noindent\textbf{Real-to-sim transfer.}
We assemble Habitat~\citep{Puig2023Habitat3A} scenes from Nymeria-Plus~\citep{detone2026nymeriaplus} training videos by registering 3D scene/object geometry, replaying participant trajectories with human avatars, and fitting scene/avatar appearance (with optional bounded obstacle repair) via OpenAI GPT-6 Astra~\citep{openai2026gpt6astra} (Figs.~\ref{fig:architecture}(c) and \ref{fig:qualitative_interaction_control_2}). Each training state provides Habitat-rendered visual frames, past motion states $\mathbf{A}_{t-T+1:t}$, a navigation goal $\mathbf{g}_t$, and Look controls $\mathbf{c}_t$ inferred by the frozen interaction module (Sec.~\ref{sec:method_interaction}) during speech events.

\begin{table*}[!t]
\centering
\caption{\textbf{Look-controlled navigation on Nymeria Unseen and Social-MP3D Zero-shot (\%).} Evaluated without and with \emph{timed Look} control under short-horizon and long-horizon execution ($\Delta\text{SR} = \text{SR}_{\text{w/ Look}} - \text{SR}_{\text{w/o Look}}$). Best and second-best per column are \textbf{bold} and \underline{underlined}. Baselines degrade under timed Look (by up to $-16.96$ SR), whereas RoboLINE changes by at most $-1.39$ and achieves the best SR and SPL across all settings.}
\label{tab:mp3d_interaction}
\small
\setlength{\tabcolsep}{1.5pt}
\begin{tabular*}{\textwidth}{@{\extracolsep{\fill}}lcccccccccc@{}}
\toprule
& \multicolumn{5}{c}{Nymeria Unseen (short-horizon)} & \multicolumn{5}{c}{Social-MP3D Zero-shot (long-horizon)} \\
\cmidrule(lr){2-6}\cmidrule(l){7-11}
& \multicolumn{2}{c}{w/o timed Look} & \multicolumn{3}{c}{w/ timed Look} & \multicolumn{2}{c}{w/o timed Look} & \multicolumn{3}{c}{w/ timed Look} \\
\cmidrule(lr){2-3}\cmidrule(lr){4-6}\cmidrule(lr){7-8}\cmidrule(l){9-11}
Method & SR $\uparrow$ & SPL $\uparrow$ & SR $\uparrow$ & SPL $\uparrow$ & $\Delta$SR $\uparrow$ & SR $\uparrow$ & SPL $\uparrow$ & SR $\uparrow$ & SPL $\uparrow$ & $\Delta$SR $\uparrow$ \\
\midrule
ORCA~\citep{orca} & $22.38$ & $21.89$ & $21.91$ & $21.28$ & $-0.47$ & $33.57\pm0.00$ & $28.80\pm0.07$ & $28.15\pm1.11$ & $24.79\pm0.76$ & $-5.42$ \\
A*~\citep{astar} & $27.27$ & $27.09$ & $26.57$ & $26.40$ & $-0.70$ & $39.58\pm0.29$ & $38.69\pm0.29$ & $34.22\pm2.58$ & $33.48\pm2.51$ & $-5.36$ \\
Falcon~\citep{falcon} & $30.94$ & $30.89$ & $29.57$ & $29.53$ & $-1.37$ & $48.76\pm1.26$ & $41.11\pm0.84$ & $31.80\pm3.41$ & $26.39\pm2.77$ & $-16.96$ \\
SocialNav-Map~\citep{zhang2025socialnav} & $\underline{50.58}$ & $\underline{50.25}$ & $\underline{49.42}$ & $\underline{49.08}$ & $-1.16$ & $\underline{52.89\pm0.88}$ & $\underline{42.02\pm1.13}$ & $\underline{46.23\pm2.44}$ & $\underline{37.34\pm1.95}$ & $-6.66$ \\
RoboLINE (Ours) & $\mathbf{58.97}$ & $\mathbf{57.53}$ & $\mathbf{59.03}$ & $\mathbf{57.60}$ & $\mathbf{+0.06}$ & $\mathbf{53.47\pm0.40}$ & $\mathbf{42.89\pm0.70}$ & $\mathbf{52.08\pm2.99}$ & $\mathbf{41.84\pm2.22}$ & $\mathbf{-1.39}$ \\
\bottomrule
\end{tabular*}
\end{table*}

\noindent\textbf{Group-relative optimization.}
Focusing on the collision-prone hard cases (Sec.~\ref{sec:method_action}), we follow Flow-GRPO~\citep{liu2025flow} to sample a group of Look-conditioned motion chunks per context $\mathcal{C}_t$ via a stochastic reverse-flow sampler and execute them through our controller (Sec.~\ref{sec:method_control}). Any static or human collision terminates the rollout. Scoring each executed rollout $i$ on terminal collision avoidance and goal arrival:
\begin{equation}
R_i=\begin{cases}
-6, & \text{collision},\\
+6, & \text{collision-free arrival at }\mathbf{g}_t,\\
-1, & \text{collision-free non-arrival}.
\end{cases}
\label{eq:posttraining_reward}
\end{equation}
trains the action module to coordinate Look-conditioned orientation shifts with collision-free goal reaching under robot constraints, updating it on mixed-reward groups with KL regularization while freezing perception and interaction.
\section{Experiments}
\label{sec:exp}
Our experiments address three key questions:
\textbf{(1)} Can our action module coordinate planned trajectories with timed Look controls under the same turn-rate and deadline constraints applied to all baselines? (Sec.~\ref{sec:exp_navigation})
\textbf{(2)} How well does our interaction module localize active speakers and forecast $0.5$\,s gaze from conversational audio, and does integrating it with the action module improve both speaker alignment and navigation safety? (Sec.~\ref{sec:exp_int_nav})
\textbf{(3)} How do our perception representations, multi-stage training, and safe fallback each contribute, and how efficient are our runtime latency and memory? (Sec.~\ref{sec:exp_ablation})
Please refer to the supplement for videos, additional results, and visualizations.

\subsection{Datasets}
\label{sec:exp_datasets}
We train and evaluate our framework across three datasets:
(1) \textbf{Nymeria-Plus}~\citep{detone2026nymeriaplus}: We train the visual tokenizer and action module on egocentric human interaction videos with device-captured root--head trajectories, and evaluate on \emph{Nymeria Unseen}, comprising $429$ episodes across $42$ held-out scenes with spatial audio and visual perception (Figs.~\ref{fig:teaser} left, and \ref{fig:qualitative_interaction_control_2}).
(2) \textbf{RL-R CHAT}~\citep{rlr-chat}: We train the spatial audio tokenizer and interaction module on multi-person egocentric conversation recordings with eye-gaze trajectories, and evaluate on $59{,}843$ windows across $16$ unseen conversation scenes (Fig.~\ref{fig:teaser} left).
(3) \textbf{Social-MP3D Zero-shot}~\citep{falcon}: We evaluate zero-shot navigation on $283$ interaction-eligible episodes across $11$ Matterport3D~\citep{Matterport3D} scenes (without audio) populated with moving human agents, where we sample interaction targets from humans within a social distance of $1.2$--$3.7$\,m along the route and a $60^{\circ}$ camera field of view.

\subsection{Experimental Setup}
\label{sec:exp_setup}
\noindent\textbf{Baselines and execution protocol.}
We compare against planners and policies with distinct observation inputs: map-based A*~\citep{astar} and FMM-based~\citep{fmm} SocialNav-Map~\citep{zhang2025socialnav} plan on depth-projected 2D occupancy maps, velocity-obstacle ORCA~\citep{orca} additionally uses observed human positions and velocities, and Falcon~\citep{falcon} is an egocentric depth-based PPO~\citep{schulman2017proximal} policy trained with privileged future human trajectories in Habitat. Since these baselines lack Look conditioning, all methods share the same Acquire/Hold turn schedule (Sec.~\ref{sec:method_control}), pausing translation to rotate toward $\mathbf{d}_t$ at the latest step that reaches $\mathbf{d}_t$ by $t+\delta_t$ under the $0.25$\,rad/step limit. On \emph{Nymeria Unseen} ($80$-step timeout), all methods predict a $2$\,s chunk and execute discrete root actions (Sec.~\ref{sec:method_control}); on \emph{Social-MP3D Zero-shot} ($500$-step timeout), our controller updates the FMM map at $30$\,Hz to select the safe discrete action matching predicted motion, re-querying our model every $0.1$\,s ($10$\,Hz) on the five latest executed states. Under this protocol, Sec.~\ref{sec:exp_navigation} supplies the same timed Look controls $\mathbf{c}_t$ to all methods to test trajectory coordination with scheduled turns, while Sec.~\ref{sec:exp_int_nav} pairs our action and interaction modules to evaluate $0.5$\,s gaze forecasting and end-to-end audio-driven navigation.

\subsection{Look-Controlled Navigation}
\label{sec:exp_navigation}

\noindent\textbf{Task and metrics.}
This task evaluates reaching a navigation goal $\mathbf{g}_t$ safely and efficiently without and with timed Look orientation requests $\mathbf{d}_t$ ($0.5$\,s deadline) on \emph{Nymeria Unseen} (episode averages) and \emph{Social-MP3D Zero-shot} (mean $\pm$ std over $3$ seeds $\times 2$ schedules). We report \emph{Success Rate (SR)} (arrival within $0.20$\,m geodesic distance of $\mathbf{g}_t$ without human collision, while validation selection also excludes static contact; see supplement), \emph{Success weighted by Path Length (SPL)}, and $\Delta\text{SR} = \text{SR}_{\text{w/ Look}} - \text{SR}_{\text{w/o Look}}$.

\noindent\textbf{Results.}
As shown in Table~\ref{tab:mp3d_interaction}, RoboLINE achieves the highest SR and SPL on both benchmarks, both without and with \emph{timed Look}. When the controller executes a Look turn on an unconditioned policy (\emph{w/o}\,$\rightarrow$\,\emph{w/ timed Look}), halting to rotate without adapting the path exposes baselines to moving pedestrians ($\Delta\text{SR}$ of $-6.66$ for FMM-based SocialNav-Map and $-16.96$ for Falcon on \emph{Social-MP3D}). In contrast, our policy integrates scheduled heading shifts directly into the planned root trajectory, maintaining strong robustness for post-turn navigation ($\Delta\text{SR}$ of $+0.06$ on \emph{Nymeria Unseen} and $-1.39$ on \emph{Social-MP3D}) and beating all Nymeria baselines even without FMM fallback ($54.87\%$ SR in Fig.~\ref{fig:training_stages} vs.\ $49.42\%$ for SocialNav-Map).

Fig.~\ref{fig:qualitative_interaction_control_2} illustrates a closed-loop rollout in a reconstructed Nymeria scene, showing our visual tokenizer segmenting static region tracks (\emph{R}) and dynamic tracks (\emph{H}) with the top-down map and rollout trajectories (top), alongside rendered views at the Look deadlines (bottom). After the reactive Look turn, both \emph{SocialNav-Map} and \emph{Falcon} collide with the walking pedestrian (or turn in place until timeout in clutter; see supplement), whereas our policy smoothly coordinates scheduled Look turns with obstacle-aware motion to arrive.

\begin{table}[!t]
\centering
\caption{\textbf{Baseline comparisons and ablation study for interaction evaluation on RL-R CHAT (scores in \%).} \emph{Perception} evaluates over the $10$\,s history and \emph{Forecast} averages $+0.25$/$+0.5$\,s gaze. \emph{Gaze} measures $15^\circ$ yaw accuracy, \emph{AS F1} measures active speaker F1, and \emph{Track} uses person tracks. Audio, transcripts, and track grounding jointly yield the best results.}
\label{tab:av_prediction}
\small
\setlength{\tabcolsep}{4pt}
\begin{tabular*}{\columnwidth}{@{\extracolsep{\fill}}lcrrr@{}}
\toprule
& &
\multicolumn{2}{c}{Perception} &
\multicolumn{1}{c}{Forecast} \\
\cmidrule(lr){3-4}\cmidrule(l){5-5}
Method & Track
& Gaze $\uparrow$ & AS F1 $\uparrow$
& Gaze $\uparrow$ \\
\midrule
Static head
& \xmark
& 40.15 & --
& 40.20 \\
Ours
& \xmark
& 53.40 & \textbf{67.04}
& \underline{53.02} \\
w/o transcription
& \cmark
& \underline{54.05} & \textbf{67.04}
& 52.46 \\
w/o audio
& \cmark
& 48.14 & 10.35
& 49.79 \\
\midrule
SELDnet~\cite{seld}
& \cmark
& 42.99 & \underline{63.62}
& 41.92 \\
Full (Ours)
& \cmark
& \textbf{55.36} & \textbf{67.04}
& \textbf{54.78} \\
\bottomrule
\end{tabular*}
\end{table}

\begin{table}[!t]
\centering
\caption{\textbf{End-to-end audio-driven navigation and Look-target ablation on Nymeria Unseen.} \emph{SR} measures goal arrival success rate, \emph{Human@$15^\circ$} measures facing the active speaker within $15^\circ$, and \emph{Target@$15^\circ$} measures facing the Look target within $15^\circ$ at deadline. Both Look-conditioned variants substantially outperform \emph{no look} on speaker alignment and SR.}
\label{tab:integration}
\small
\setlength{\tabcolsep}{1.5pt}
\renewcommand{\arraystretch}{1.05}
\begin{tabular*}{\columnwidth}{@{\extracolsep{\fill}}lccc@{}}
\toprule
Look target & SR $\uparrow$ & \shortstack{Human@$15^\circ$$\uparrow$} & \shortstack{Target@$15^\circ$$\uparrow$} \\
\midrule
no look (Ours) & $47.92\pm2.91$ & $38.18\pm1.94$ & $34.49\pm1.96$ \\
pred. gaze (Ours) & $\underline{52.65\pm2.25}$ & $\underline{64.32\pm0.94}$ & $\mathbf{85.49\pm0.41}$ \\
GT person (Ours) & $\mathbf{54.55\pm2.69}$ & $\mathbf{86.59\pm0.94}$ & $\underline{79.46\pm0.00}$ \\
\bottomrule
\end{tabular*}
\end{table}

\subsection{Interaction-Aware Navigation}
\label{sec:exp_int_nav}
\label{sec:exp_interaction}

\noindent\textbf{Task and metrics.}
We evaluate our interaction module on RL-R CHAT~\citep{rlr-chat} using \emph{Active-Speaker (AS) F1} and $15^{\circ}$ yaw-bin \emph{Gaze Accuracy} over the $10$\,s history ($40$ windows at $4$\,Hz) and $0.5$\,s forecast (averaged over $+0.25$\,s and $+0.5$\,s), and evaluate end-to-end navigation with audio-driven timed Look orientation on \emph{Nymeria Unseen}. Whenever active speech occurs within the past $0.5$\,s, forecasted gaze at $+0.25$\,s and $+0.5$\,s serves as Look controls for the action module. Alongside \emph{SR}, we report \emph{Human@$15^\circ$} and \emph{Target@$15^\circ$}, the percentage of interaction windows where executed root yaw aligns within $15^\circ$ of the active speaker (within $0.5$\,s) and requested Look direction $\mathbf{d}_t$ (at deadline).

\begin{figure}[!t]
\centering
\includegraphics[width=0.8\columnwidth]{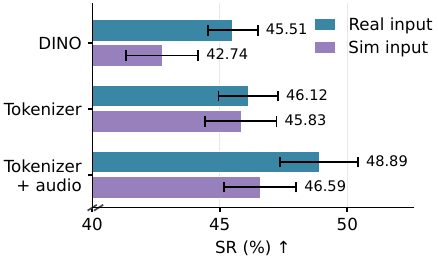}
\vspace{-2mm}
\caption{\textbf{Perception ablation on Nymeria Unseen} (before post-training and fallback). \emph{Tokenizer} narrows the \emph{Real}--\emph{Sim} gap vs.\ \emph{DINO}; adding \emph{audio} gets top SR.}
\label{fig:perception_ablation}
\end{figure}

\noindent\textbf{Results.}
On RL-R CHAT (Table~\ref{tab:av_prediction}), removing spatial audio (\emph{w/o audio}) collapses active-speaker detection ($67.04\% \rightarrow 10.35\%$ AS F1) and drops forecasted gaze by $4.99$ points, whereas reactive current-speaker localization (SELDnet~\citep{seld}, $63.62\%$ AS F1) cannot anticipate turn-taking, trailing our model (\emph{Full}) by $12.86$ points in forecasted gaze needed to provide lead time under the $0.25$\,rad/step turn limit (see supplement). Transferring this module zero-shot to \emph{Nymeria Unseen} without safe fallback to isolate the learned policy (Table~\ref{tab:integration}), enabling forecasted Look controls (\emph{pred.\ gaze}) boosts speaker alignment by $+26.14$ points in Human@$15^\circ$ ($85.49\%$ Target@$15^\circ$) and improves SR by $+4.73$ points ($+6.63$ with \emph{GT person}) over \emph{no look}. Unlike unconditioned policies in Table~\ref{tab:mp3d_interaction} whose SR drops when pausing to turn, our Look-conditioned system adjusts post-turn paths around nearby pedestrians (Fig.~\ref{fig:qualitative_interaction_control_2}).

\subsection{Ablation Study}
\label{sec:exp_ablation}

\noindent\textbf{Perception design and domain robustness.}
Fig.~\ref{fig:perception_ablation} examines how perception design affects navigation and real-to-sim transfer. Pooling full-frame \emph{DINO} features suffers a $2.77$-point SR drop from real to simulated RGB, whereas our entity-aware visual \emph{Tokenizer} maintains a $0.29$-point gap by abstracting scenes into 3D-grounded static clusters and dynamic tracks, decoupling spatial reasoning from pixel-level domain shifts. Replacing \emph{DINO} with our \emph{Tokenizer} raises simulated SR by $+3.09$ points, and adding spatial audio (\emph{Tokenizer + audio}) adds a further $+0.76$ ($+3.85$ total over \emph{DINO}). Moreover, zeroing out or permuting track appearance features at inference degrades 3D track reconstruction ADE ($6.51 \rightarrow 20.75$ and $10.61$\,cm) and drops navigation SR by $5.24$ and $3.64$ points (see supplement), showing that our cross-track encoder relies on entity appearance for 3D tracking and navigation.

\begin{figure}[!t]
\centering
\includegraphics[width=0.92\columnwidth]{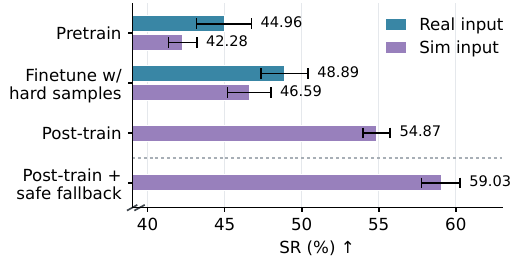}
\vspace{-2mm}
\caption{\textbf{Training ablation on Nymeria Unseen.} Sequentially adding hard-sample fine-tuning, real-to-sim post-training, and safe fallback steadily improves SR to $59.03\%$.}
\label{fig:training_stages}
\end{figure}

\noindent\textbf{Importance of multi-stage training.}
Fig.~\ref{fig:training_stages} shows that each stage adds SR over \emph{Pretrain} ($+16.75$ total): \emph{Finetune w/ hard samples} (Sec.~\ref{sec:method_action}) targets straight-line imitation bias in clutter ($+4.31$ SR), real-to-sim Flow-GRPO \emph{Post-train} (Sec.~\ref{sec:method_posttraining}) gives the largest gain ($+8.28$ SR) by targeting the human--robot embodiment gap under rapid Look turns, and \emph{+ safe fallback} (Sec.~\ref{sec:method_control}) targets boundary collisions ($+4.16$).

\noindent\textbf{Runtime and efficiency.}
On a single NVIDIA H100 GPU, visual feature extraction runs at ${\sim}12.8$\,FPS ($>10$\,Hz), the visual tokenizer ($4.5$\,ms) and interaction module ($97.6$\,ms) emit $\mathbf{c}_t$ in ${\approx}102$\,ms (well within the $0.5$\,s Look window), and the action module predicts each $2$\,s chunk in $0.45$\,s ($>4\times$ faster than its $2$\,s execution horizon). Our core modules use ${\approx}0.41$\,GiB combined and ${\sim}12.8$\,GiB peak memory (with foundation models), within the memory budget of $16$\,GB Jetson Orin NX or $32$\,GB AGX Orin (details in supplement).
\section{Conclusion}
\label{sec:conclusion}
We presented \emph{RoboLINE}, the first-of-its-kind multimodal framework for learning interaction-aware navigation, a fundamental HRI capability, from egocentric human videos. Using spatially-grounded visual and spatial audio tokens, our model forecasts timed Look controls within a natural reaction window while pursuing an independent goal, and generates coordinated root--head motion via conditional flow matching, adapted to safe robot execution through retargeting and simulation post-training. Experiments show ours outperforms baselines in active-speaker gaze forecasting and in collision-free arrival and path efficiency under timed Look requests, while substantially improving speaker alignment over unconditioned navigation, establishing a new state of the art for interaction-aware navigation.
\subsection{Limitations and Future Work}
Our approach is currently limited by disjoint seated-conversation and mobile-activity datasets lacking unified annotations for mobile conversational navigation, alongside real-to-sim gaps in visual rendering and static audio replay that restrict post-training to short horizons. Future work will curate unified real-world datasets, build higher-fidelity visual and spatial audio simulation pipelines for long-horizon training, and extend our retargeting controller to robots with articulated pan--tilt heads.

\section{Acknowledgment}
We thank David Luebke for his feedback and Zhengyi Luo and Chenran Li for their advice on reinforcement learning. We also thank Michael Stengel, Mohammed Karamathulla, Yuke Zhu, and Jeremy Chimienti for supporting data collection, and Rachel Vance and Angad Dhupar for helping us access compute resources.

\FloatBarrier
{
    \small
    \bibliographystyle{ieeenat_fullname}
    \bibliography{main}
}
\clearpage
\appendix
\setcounter{equation}{0}
\renewcommand{\theequation}{S\arabic{equation}}
\renewcommand{\theHequation}{supp.eq.\arabic{equation}}
\setcounter{table}{0}
\renewcommand{\thetable}{S\arabic{table}}
\renewcommand{\theHtable}{supp.\arabic{table}}
\setcounter{figure}{0}
\renewcommand{\thefigure}{S\arabic{figure}}
\renewcommand{\theHfigure}{supp.fig.\arabic{figure}}
\newcounter{supplalg}
\newcounter{savedsuppltable}
\setcounter{topnumber}{3}
\setcounter{bottomnumber}{2}
\setcounter{totalnumber}{4}
\setcounter{dbltopnumber}{3}
\renewcommand{\topfraction}{0.92}
\renewcommand{\bottomfraction}{0.8}
\renewcommand{\textfraction}{0.06}
\renewcommand{\floatpagefraction}{0.85}
\renewcommand{\dbltopfraction}{0.92}
\renewcommand{\dblfloatpagefraction}{0.85}

\section{Overview of Appendix}
\label{sec:suppl_summary}
\noindent This appendix is organized into six parts:
\begin{enumerate}
\setlength{\itemsep}{1pt}
    \item \textbf{Supplementary Video and Simulated G1 Demos on Real-World Captures (Sec.~\ref{sec:suppl_video}):} Supplementary video and construction of zero-shot simulated Unitree G1 demonstrations on real-world Project Aria captures.
    \item \textbf{Implementation Details (Sec.~\ref{sec:exp_implementation}):} Operating rates, module architectures, hard-sample filtering and fine-tuning, robot control, and real-to-sim scene construction (Tables~\ref{tab:suppl_clocks}--\ref{tab:suppl_hyperparams}; Algorithm~\ref{alg:suppl_astra}; Figs.~\ref{fig:suppl_arch_perception}--\ref{fig:suppl_arch_action}).
    \item \textbf{Details of Evaluations (Sec.~\ref{sec:suppl_eval_details}):} Per-benchmark execution protocols, camera embodiment on \emph{Social-MP3D Zero-shot}, and metric definitions including strict collision-free success (Table~\ref{tab:suppl_cfsr}).
    \item \textbf{Additional Quantitative Results (Sec.~\ref{sec:suppl_additional_results}):} Post-training strategy and reward ablations, track appearance ablations, and runtime/memory benchmarks (Tables~\ref{tab:suppl_reward_spec}--\ref{tab:efficiency}; Fig.~\ref{fig:suppl_grpo_trends}).
    \item \textbf{Additional Qualitative Results (Sec.~\ref{sec:suppl_qualitative}):} Navigation in cluttered scenes and multi-person conversational gaze forecasting (Figs.~\ref{fig:qualitative_interaction_control}--\ref{fig:interaction_vis}).
    \item \textbf{Potential Negative Societal Impacts (Sec.~\ref{sec:suppl_impacts}):} Bystander privacy, physical safety around humans, and deployment safeguards.
\end{enumerate}

\section{Supplementary Video and Simulated G1 Demos on Real-World Captures}
\label{sec:suppl_video}
\label{sec:suppl_real_demo}
Please watch the \href{https://research.nvidia.com/labs/amri/projects/RoboLINE/#film}{supplementary video} on our \href{https://research.nvidia.com/labs/amri/projects/RoboLINE}{project webpage}.

\begin{table*}[!t]
\centering
\caption{\textbf{Operating rates and input--output representations across modules} (Sec.~\ref{sec:method_overview}). $T=20$ and $H=20$ denote observation and prediction horizons at $10$\,Hz, $K \le 50$ is the number of visual object tracks, and $\mathcal{F}_t$ is the current head frame at time $t$.}
\label{tab:suppl_clocks}
\small
\setlength{\tabcolsep}{3pt}
\renewcommand{\arraystretch}{1.24}
\begin{tabular*}{\textwidth}{@{\extracolsep{\fill}}lcccl@{}}
\toprule
Module & Rate \& Window & Frame & Output Shape & Representation \\
\midrule
Visual feature extraction & $10$\,Hz, $2$\,s ($T{=}20$) & $\mathcal{F}_t$ & $20{\times}K{\times}(1024{+}5)$ & Track DINO features \& 3D positions ($K{\le}50$) \\
Visual tokenizer & $10$\,Hz, $2$\,s ($T{=}20$) & $\mathcal{F}_t$ & $(1{+}50) \times 1024$ & Global \emph{scene}, \emph{Dynamic}, and \emph{Static tokens} \\
\addlinespace[3pt]
SceneBind audio branch & $4$\,Hz, $10$\,s ($40$ steps) & $\mathcal{F}_t$ & $40 \times 513$ & Speaker azimuth, distance \& confidence \\
Audio--text fusion & $4$\,Hz, $10$\,s ($40$ steps) & $\mathcal{F}_t$ & $40 \times 192$ & $4$\,Hz audio--text tokens \\
Interaction module & $4$\,Hz ($+0.25$\,s, $+0.5$\,s) & $\mathcal{F}_t{\to}\text{World}$ & $2 \times 2$ & Timed \emph{Look controls} $\mathbf{c}_t = (\mathbf{d}_t, \delta_t)$ \\
\addlinespace[3pt]
Conditional action module & $10$\,Hz, $2$\,s ($H{=}20$) & $\mathcal{F}_t$ & $20 \times 12$ & Future root--head motion $\hat{\mathbf{A}}_{t+1:t+H}$ \\
Retargeting \& control & $10$\,Hz / $30$\,Hz & World & Discrete action & \emph{Forward}, \emph{Turn Left/Right}, \emph{Stop} \\
\bottomrule
\end{tabular*}
\end{table*}

\noindent\textbf{Simulated G1 demos on real-world Aria captures.}
To illustrate multimodal generalization beyond public benchmarks (Nymeria-Plus~\citep{detone2026nymeriaplus} and RL-R CHAT~\citep{rlr-chat}), we collect indoor multi-person conversation captures with time-synchronized Project Aria glasses~\citep{engel2023projectaria} with participant consent and visualize simulated Unitree G1~\citep{unitree2024g1} execution. We register participants via Aria Machine Perception Services (MPS) SLAM (with automated face blurring on RGB video and rear-stereo $16$\,kHz speech extraction), reconstruct textured metric room meshes and navmeshes in Habitat~\citep{Puig2023Habitat3A} from person-masked keyframes via COLMAP, OpenMVS, and OpenAI GPT-6 Astra~\citep{openai2026gpt6astra}, and animate surrounding participants along their tracked headset paths on rigged SMPL-X avatars using $10$\,Hz PEAR~\citep{Wu2026PEARPE} joint rotations and offline appearance fitting (Sec.~\ref{sec:suppl_impl_astra}). Given the recorded $2.0$\,s video and $10.0$\,s audio history, \emph{RoboLINE} runs zero-shot to forecast timed Look controls and $2.0$\,s motion plans that execute in Habitat and render kinematically on a Unitree G1 asset with a recorded SONIC~\citep{luo2026sonic} gait cycle (Sec.~\ref{sec:suppl_impl_control}).

\section{Implementation Details}
\label{sec:exp_implementation}

\begin{figure*}[!t]
    \centering
    \includegraphics[width=1.0\textwidth]{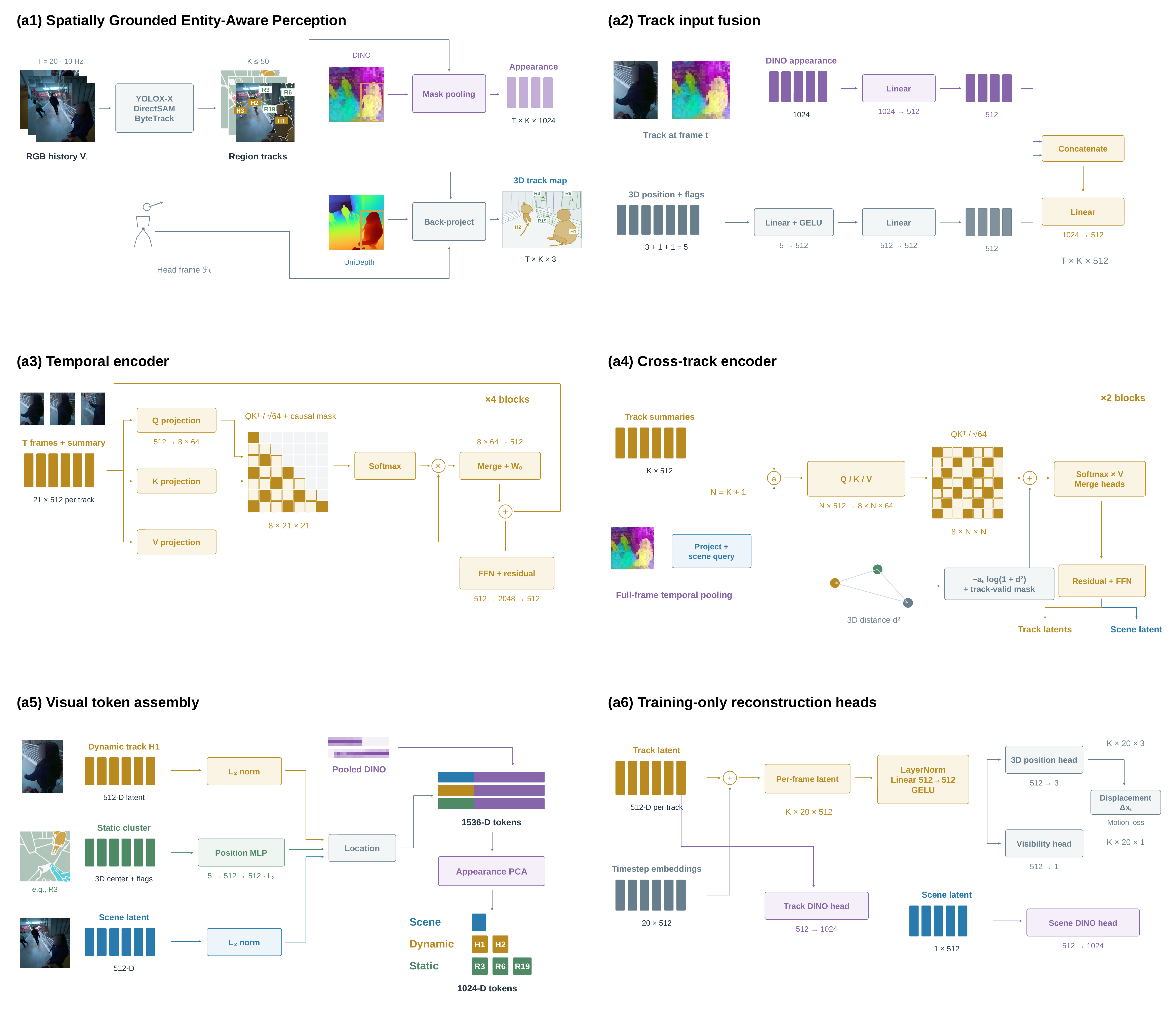}
    \vspace{-2mm}
    \caption{\textbf{Visual tokenizer for spatially grounded entity-aware perception} (Sec.~\ref{sec:method_perception}). \textbf{(a1--a2)} Region tracks and per-frame feature fusion in $\mathcal{F}_t$. \textbf{(a3--a4)} Temporal and Cross-track encoders. \textbf{(a5)} Scene (blue), Dynamic (gold), and Static (green) tokens before and after PCA on DINO appearance (purple). \textbf{(a6)} Training-only reconstruction heads.}
    \label{fig:suppl_arch_perception}
\end{figure*}

\subsection{Formulation and Overview}
\label{sec:suppl_clocks}
\begin{table}[!ht]
\centering
\caption{\textbf{Layer-by-layer network configurations} (Secs.~\ref{sec:method_perception}--\ref{sec:method_action}). \emph{Transf.} and \emph{Dec.} denote transformer and transformer decoder layers, \emph{h} denotes attention heads, \emph{cond.\ proj.} denotes conditioning projection, \emph{RoPE} denotes rotary position embeddings, and $K \le 50$ is the number of visual object tracks (output shapes omit batch size).}
\label{tab:suppl_arch_spec}
\small
\setlength{\tabcolsep}{1.5pt}
\renewcommand{\arraystretch}{1.20}
\begin{tabular*}{\columnwidth}{@{\extracolsep{\fill}}llc@{}}
\toprule
Component & Layers \& Width & Output Shape \\
\midrule
\multicolumn{3}{@{}l}{\textbf{Visual Tokenizer} \emph{(Fig.~\ref{fig:suppl_arch_perception})}} \\
Track input fusion & $2$-layer MLP ($512$) & $20{\times}K{\times}512$ \\
\emph{Temporal encoder} & $4\times$ Transf.\ ($512$, $8$h) & $K \times 512$ \\
\emph{Cross-track encoder} & $2\times$ Transf.\ ($512$, $8$h) & $(K{+}1){\times}512$ \\
\emph{Position MLP} (static) & $2$-layer MLP ($5{\to}512$) & $K \times 512$ \\
Token assembly (PCA) & Linear ($1536{\to}1024$) & $(1{+}50){\times}1024$ \\
Training decoders & MLP / Linear ($512$) & $K{\times}20{\times}(3,1)$ \\
\addlinespace[3pt]
\multicolumn{3}{@{}l}{\textbf{Spatial Audio \& Interaction} \emph{(Fig.~\ref{fig:suppl_arch_interaction})}} \\
SceneBind audio branch & $10$-slot Dec.\ ($512$, $8$h) & $40 \times 513$ \\
\emph{Audio--text fusion} & Gated MLP ($192$) & $40 \times 192$ \\
\emph{Gaze forecast} transf. & $2\times$ Transf.\ ($192$, $4$h) & $42 \times 192$ \\
\emph{Gaze forecast} head & $2$-layer MLP ($192{\to}2$) & $2 \times 2$ \\
\addlinespace[3pt]
\multicolumn{3}{@{}l}{\textbf{Conditional Action Module} \emph{(Fig.~\ref{fig:suppl_arch_action})}} \\
Context self-attention & $2\times$ Transf.\ ($512$, $8$h) & ${\le}59 \times 512$ \\
Query \& cond.\ proj. & Linear + RoPE ($512$) & $25 \times 512$ \\
Conditional flow transf. & $12\times$ Transf.\ ($512$, $8$h) & $20 \times 512$ \\
Velocity head $v_{\theta}$ & Linear ($512{\to}12$) & $20 \times 12$ \\
\bottomrule
\end{tabular*}
\end{table}

\emph{RoboLINE} trains its visual tokenizer, spatial audio branch, interaction module, and conditional action module modularly over frozen visual and speech foundation backbones (Sec.~\ref{sec:method_overview}). Table~\ref{tab:suppl_clocks} summarizes the operating rates and representations across modules, and Table~\ref{tab:suppl_arch_spec} lists the layer-by-layer network configurations. All 3D entity tracks, Look directions $\mathbf{d}_t$, and root--head states $\mathbf{A}_{\tau} \in \mathbb{R}^{12}$ (Sec.~\ref{sec:method_overview}) are expressed in the current head frame $\mathcal{F}_t = (\mathbf{p}^h_t, \boldsymbol{\omega}^h_t)$. Across the $T=20$ ($2.0$\,s at $10$\,Hz) visual window, all $20$ frames construct visual entity tracks, whereas the conditional action module takes only the latest $5$ observed poses ($0.5$\,s) from $\mathbf{A}_{t-T+1:t}$ so short-term momentum does not overpower visual and goal conditioning. Likewise, the $4$\,Hz interaction module (Sec.~\ref{sec:method_interaction}) ingests the full $10.0$\,s ($40$-step at $4$\,Hz) head-rotation history aligned with its $10.0$\,s audio--text buffer to capture conversational turn-taking, whereas the action module consumes the latest $2.0$\,s ($8$ steps at $4$\,Hz) of interaction context tokens alongside timed \emph{Look controls} $\mathbf{c}_t = (\mathbf{d}_t, \delta_t)$, mapping $+0.25$\,s and $+0.5$\,s deadlines to $10$\,Hz action steps $2$ ($+0.20$\,s) and $5$ ($+0.50$\,s).

\subsection{Spatially Grounded Entity-Aware Perception}
\label{sec:suppl_impl_perception}

\begin{figure*}[!t]
    \centering
    \includegraphics[width=1.0\textwidth]{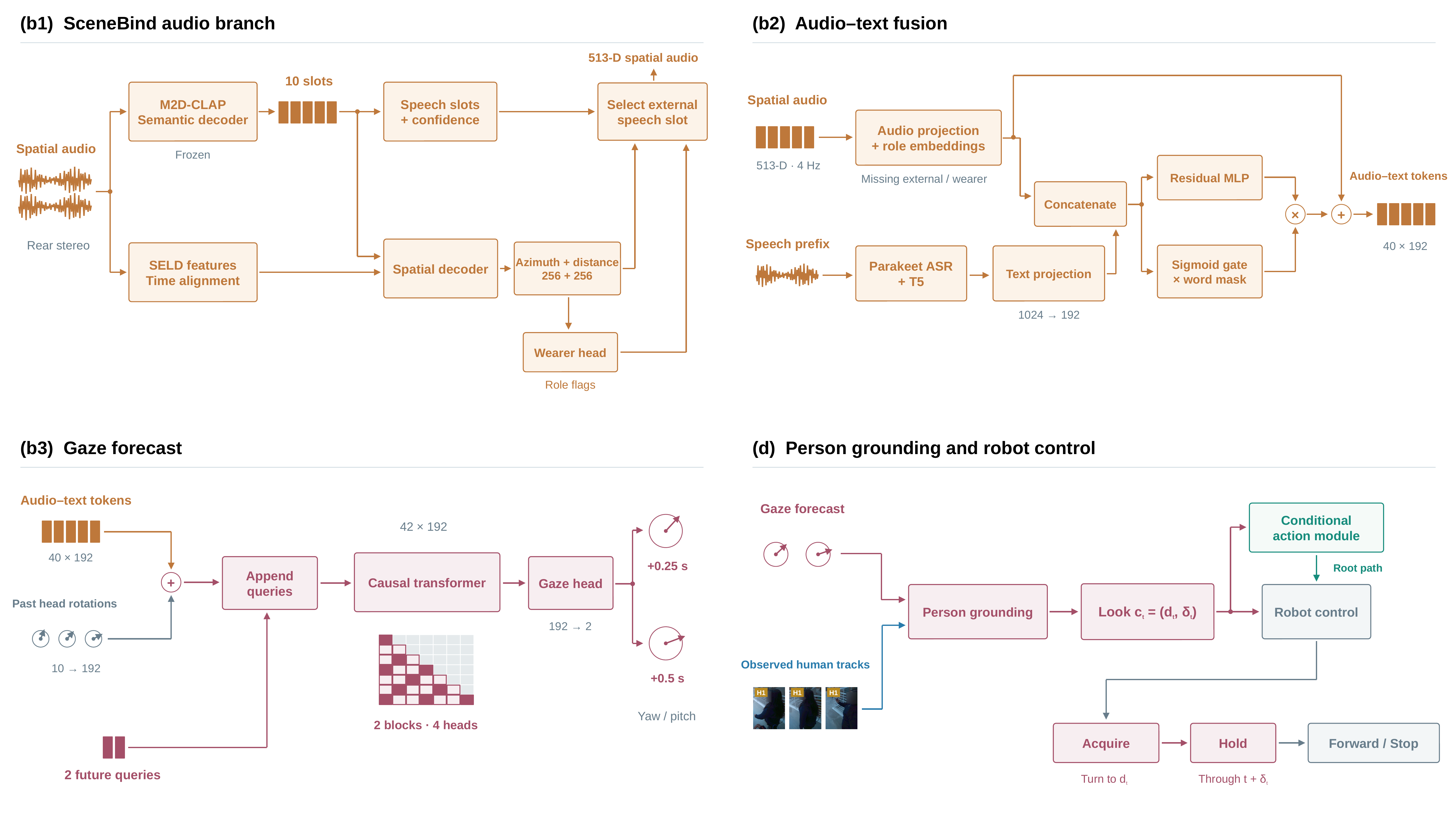}
    \vspace{-2mm}
    \caption{\textbf{Spatial audio, gaze forecast, and timed Look control} (Secs.~\ref{sec:method_perception}, \ref{sec:method_interaction}, \ref{sec:method_control}). \textbf{(b1)} Given frozen M2D-CLAP~\citep{Niizumi2025M2DCLAPEG} features, SceneBind selects an external speech slot by role and confidence. \textbf{(b2)} A gated residual fuses spatial audio with causal Parakeet--T5 features on steps with transcribed words ($4$\,Hz). \textbf{(b3)} Audio--text tokens and past head rotations condition two gaze queries at $+0.25$ and $+0.5$\,s. \textbf{(d)} Person grounding uses observed human tracks to form $\mathbf{c}_t=(\mathbf{d}_t,\delta_t)$ for the action module and robot controller. The controller acquires the heading, holds through the deadline, then resumes navigation.}
    \label{fig:suppl_arch_interaction}
\end{figure*}

\noindent\textbf{Visual representation (Fig.~\ref{fig:suppl_arch_perception}(a1)).}
Each $2.0$\,s video window $\mathbf{V}_t$ contains $T=20$ rectified $1{,}024 \times 1{,}024$ RGB frames at $10$\,Hz. Frozen YOLOX-X and ByteTrack~\citep{zhang2022bytetrack} track object detections within each window, while DirectSAM~\citep{directsam} segments per-frame regions. Regions with $\ge 70\%$ pixel overlap inside a detection box are merged into that detection; remaining regions ($\ge 128$ pixels) are linked across frames via greedy 2D box IoU as static region tracks (\emph{R}). Tracks require at least $5$ observations spanning $\ge 0.5$\,s, and windows exceeding $K=50$ candidates keep all person tracks while filtering short or distant non-person tracks. Per frame, frozen DINOv2~\citep{oquab2023dinov2} ViT-L/14 extracts area-weighted mask features and full-frame features (\emph{Full-frame temporal pooling}). On recorded RGB, frozen UniDepthV2~\citep{piccinelli2026unidepthv2} ViT-L/14 estimates metric depth, and valid mask depth pixels ($[0.15, 20]$\,m) are back-projected into $\mathcal{F}_t$ to take their median 3D position per track; in simulation, the same visual frontend pairs rendered RGB with rendered metric depth.

\noindent\textbf{Visual tokenizer (Fig.~\ref{fig:suppl_arch_perception}(a2--a6); Table~\ref{tab:suppl_arch_spec}).}
All transformer blocks use Pre-LayerNorm and GELU feed-forward layers ($4\times$ width, dropout $0.1$). Per-frame DINO mask features and $5$-D track geometry ($3$D coordinates in $\mathcal{F}_t$ plus depth-validity and visibility indicators) fuse per frame and pass through the $4$-layer causal \emph{Temporal encoder} to produce one $512$-D summary per track. In the $2$-layer \emph{Cross-track encoder}, a learned query added to projected \emph{Full-frame temporal pooling} DINO features is prepended to the $K$ track summaries, and all valid tracks attend across one another with a learned log-distance bias from squared 3D track separation $d^2$, yielding one $512$-D global scene latent and $K$ per-track $512$-D latents. Static region tracks (\emph{R}) and stationary object categories (excluding people) are grouped into \emph{static clusters} via complete-link clustering ($\le 0.6$\,m distance, $\ge 0.85$ appearance cosine similarity) and encoded from their median 3D centers via the shared \emph{Position MLP}. Concatenating each $L_2$-normalized $512$-D location feature with its $1{,}024$-D pooled DINO feature forms a $1{,}536$-D token (Sec.~\ref{sec:method_perception}), whose $1{,}024$-D appearance slice is projected via training-set PCA to $512$-D and normalized to form $1{,}024$-D \emph{Dynamic}, \emph{Static}, and \emph{scene tokens}. During training ($50$ epochs; Table~\ref{tab:suppl_hyperparams}), auxiliary heads (discarded at inference) decode dynamic track latents into per-frame 3D positions ($\mathcal{L}_{\mathrm{xyz}}$), frame-to-frame displacements ($\Delta\mathbf{x}_t = \mathbf{x}_{t+1} - \mathbf{x}_t$, upweighted on person tracks), visibility BCE ($\mathcal{L}_{\mathrm{vis}}$), and cosine DINO reconstruction on dynamic tracks ($\mathcal{L}_{\mathrm{track\,DINO}}$) and the global scene latent ($\mathcal{L}_{\mathrm{scene\,DINO}}$):
\begin{equation}
\begin{aligned}
\mathcal{L}_{\mathrm{tok}} &= 4\mathcal{L}_{\mathrm{xyz}} + 100\mathcal{L}_{\mathrm{person}\,\Delta x} + 10\mathcal{L}_{\mathrm{other}\,\Delta x} \\
&\quad + \mathcal{L}_{\mathrm{vis}} + \mathcal{L}_{\mathrm{track\,DINO}} + 0.5\mathcal{L}_{\mathrm{scene\,DINO}},
\end{aligned}
\label{eq:suppl_tok_loss}
\end{equation}
using confidence-weighted Smooth-$L_1$ against UniDepthV2 3D targets (evaluated via held-out test ADE/FDE in Table~\ref{tab:appearance_ablation}).

\noindent\textbf{Spatial audio (Fig.~\ref{fig:suppl_arch_interaction}(b1)).}
Rear-stereo $16$\,kHz audio over the $10$\,s history ($40$ steps at $4$\,Hz) is processed by the $10$-slot \emph{SceneBind audio branch}~\citep{chen2026scenebind}. Specifically, pretrained SceneBind models 3D sound-event azimuth, elevation, and distance using a frozen M2D-CLAP~\citep{Niizumi2025M2DCLAPEG} audio--language encoder and a $10$-slot semantic decoder (treating slots whose top-$3$ semantic tags contain speech as speech candidates). Because rear-stereo glasses microphones primarily resolve horizontal cues and conversational interlocutors sit or stand near eye level, we freeze M2D-CLAP, the semantic decoder, and the pretrained elevation head (excluding elevation from the exported vector) while fine-tuning external-speaker azimuth ($256$-D), distance ($256$-D), confidence, auxiliary $24$-bin azimuth, and wearer-role heads on RL-R CHAT~\citep{rlr-chat} (Table~\ref{tab:suppl_hyperparams}) via Hungarian matching against active speakers (wrapped Smooth-$L_1$ scaled by $30^{\circ}$ and $1$\,m, $24$-bin azimuth weight $0.05$, wearer BCE weight $0.25$, and $50\%$ stereo reflection). At each $4$\,Hz step, we export the highest-confidence external speech slot (confidence $\ge 0.5$, non-wearer role) as a $513$-D horizontal localization vector ($256$-D azimuth, $256$-D distance, $1$-D confidence, zeroed when inactive) alongside external-speech and wearer-speech role indicators.

\begin{figure*}[!t]
    \centering
    \includegraphics[width=1.0\textwidth]{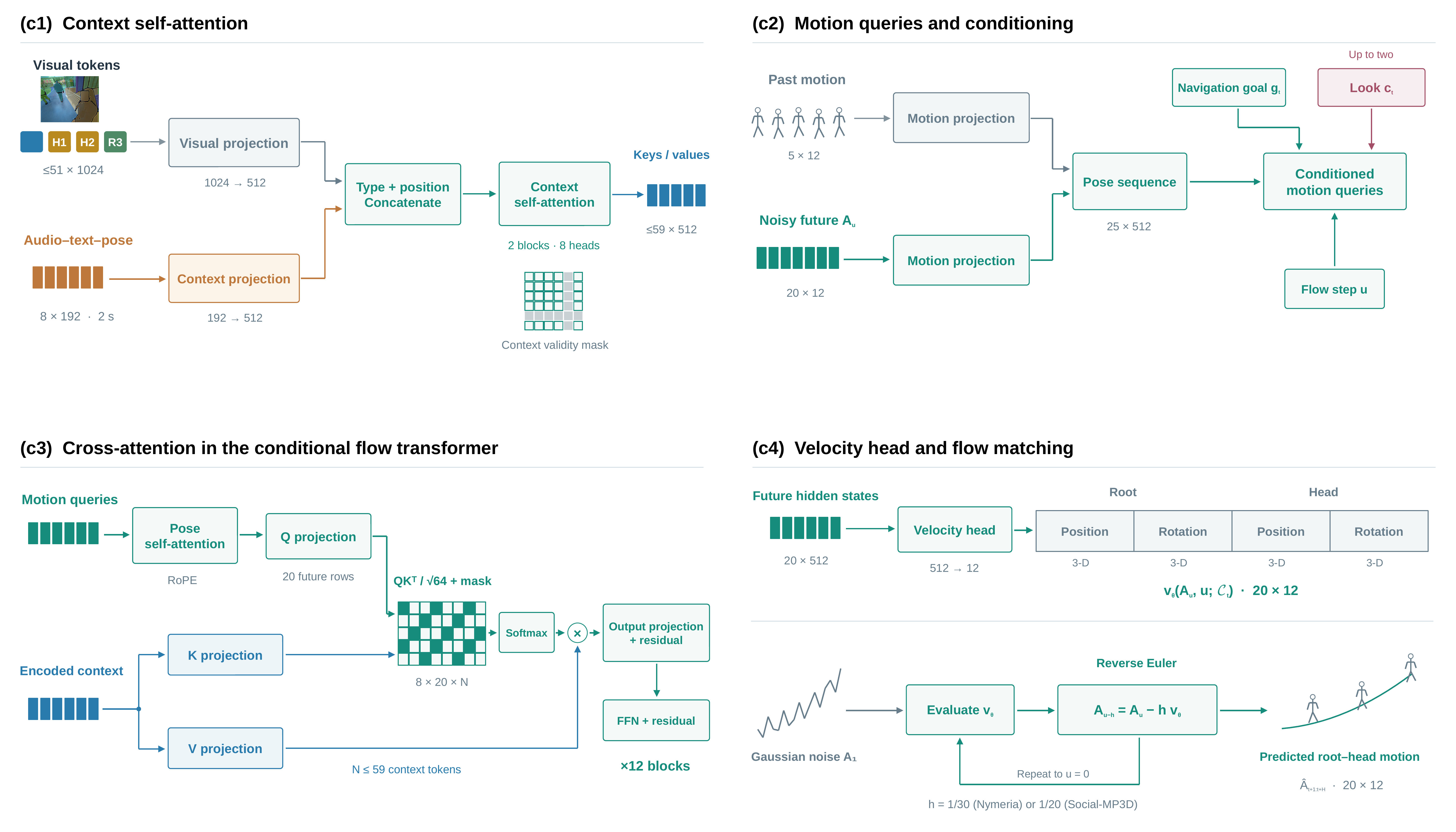}
    \vspace{-2mm}
    \caption{\textbf{Conditional action module} (Sec.~\ref{sec:method_action}). \textbf{(c1)} Context self-attention encodes visual and audio--text--pose tokens as keys and values. \textbf{(c2)} Five past poses and $20$ noisy future poses form the motion queries, conditioned on $\mathbf{g}_t$, up to two Look controls $\mathbf{c}_t$, and flow step $u$. \textbf{(c3)} After pose self-attention, the future queries cross-attend to the encoded context. \textbf{(c4)} The velocity head predicts the flow field $v_\theta$ over $20$ future $12$-D root--head states. Reverse Euler integration from noise yields the motion chunk $\hat{\mathbf{A}}_{t+1:t+H}$.}
    \label{fig:suppl_arch_action}
\end{figure*}

\begin{table*}[!t]
\centering
\caption{\textbf{Training hyperparameters across modules and stages} (Secs.~\ref{sec:method_perception}--\ref{sec:method_posttraining}). \emph{Pretrain}, \emph{Finetune w/ hard samples}, and \emph{Post-train} correspond to the three action training stages evaluated in Sec.~\ref{sec:exp_ablation}; \emph{KL} denotes the Flow-GRPO KL regularization weight, and \emph{ep.}/\emph{upd.} denote epochs/updates. Supervised stages use AdamW on $8$ GPUs in BF16 precision.}
\label{tab:suppl_hyperparams}
\small
\setlength{\tabcolsep}{2.4pt}
\renewcommand{\arraystretch}{1.22}
\begin{tabular*}{\textwidth}{@{\extracolsep{\fill}}llcccc@{}}
\toprule
Module / Stage & Dataset / Split & Batch & Learning Rate & Weight Decay & Schedule \\
\midrule
Visual tokenizer & Nymeria-Plus ($429{,}111$) & $1{,}024$ & $2 \times 10^{-4}$ & $0.05$ & $50$ epochs \\
SceneBind audio branch & RL-R CHAT & $512$ & $10^{-5}$--$3{\times}10^{-4}$ & $0.01$ & Early stop ($\le 200$ ep.) \\
Interaction module & RL-R CHAT & $512$ & $3{\times}10^{-4}{\to}3{\times}10^{-5}$ & $0.01$ & Early stop ($\le 30$ ep.) \\
\addlinespace[3pt]
Action: \emph{Pretrain} & Nymeria-Plus ($423{,}827$) & $1{,}024$ & $5{\times}10^{-6}{\to}10^{-6}$ & $0.05$ & $200$ epochs \\
Action: \emph{Finetune w/ hard samples} & Nymeria-Plus ($1{,}458$ hard) & $64$ & $5{\times}10^{-6}{\to}10^{-6}$ & $0.05$ & Early stop (val.\ CF-SR) \\
Action: \emph{Post-train} (Flow-GRPO) & Nymeria-Plus ($1{,}458{\times}8$) & $11{,}664$ & $1 \times 10^{-5}$ & $0.0$ (KL $0.02$) & $5{,}000$ upd.\ (best val.\ CF-SR) \\
\bottomrule
\end{tabular*}
\end{table*}

\subsection{Interaction Module}
\label{sec:suppl_impl_interaction}
Following Sec.~\ref{sec:method_interaction} and Fig.~\ref{fig:suppl_arch_interaction}(b2--d), the interaction module comprises three stages:
(1) \emph{Audio--text fusion:} Frozen Parakeet~\citep{parakeet} TDT 0.6B transcribes each $0.25$\,s step from its causal audio prefix ($\le 10$\,s), and frozen T5~\citep{T5} v1.1 Large encodes contextual subword features aligned by word duration. Projected $513$-D spatial audio (using a learned $192$-D missing-external embedding when no external speaker is active and adding a learned wearer embedding during wearer speech) is fused with projected T5 features ($1{,}024 \to 192$) through a $192$-D gated residual MLP (masked on steps without transcribed words).
(2) \emph{Gaze forecast:} Each of the $40$ historical $4$\,Hz steps ($10$\,s) adds observed head rotation relative to $\mathcal{F}_t$ (flattened $3 \times 3$ rotation matrix plus validity indicator, projected to $192$-D), followed by two learnable future queries at $+0.25$\,s and $+0.5$\,s ($42$ tokens total). Two Pre-LN causal self-attention layers (width $192$, $4$ heads, zero attention dropout) predict bounded yaw $\psi = \pi\tanh(y)$ and pitch $\phi = \frac{\pi}{2}\tanh(p)$, trained with Smooth-$L_1$ angular loss scaled by $15^{\circ}$ with inverse-square-root $24$-bin yaw reweighting (clipped to $[0.5, 2.0]$).
(3) \emph{Person grounding:} Predicted external speech azimuth and distance match observed human tracks for active-speaker identification, while person-track grounding refines forecasted gaze onto observed people (Sec.~\ref{sec:method_interaction}) to form $\mathbf{c}_t = (\mathbf{d}_t, \delta_t)$.

\subsection{Conditional Action Module and Hard-Sample Fine-Tuning}
\label{sec:suppl_impl_action}

\noindent\textbf{Architecture and pretraining (Fig.~\ref{fig:suppl_arch_action}; Tables~\ref{tab:suppl_arch_spec}--\ref{tab:suppl_hyperparams}).}
With frozen perception and interaction encoders, a $2$-layer self-attention encoder fuses up to $51$ visual tokens ($1{,}024 \to 512$) with the latest $8$ interaction context tokens ($192 \to 512$, $2.0$\,s at $4$\,Hz; $62.21$\,M parameters total, or $62.11$\,M for the audio-free variant). In the $12$-layer conditional flow transformer with rotary position embeddings (RoPE), the $25$ pose tokens ($5$ latest observed poses plus $20$ noisy future tokens $\mathbf{A}_u$, conditioned on flow step $u$, 3D goal $\mathbf{g}_t$, and up to two timed Look controls $\mathbf{c}_t$) self-attend before cross-attending to the perception context $\mathcal{C}_t$. The linear head predicts $v_{\theta}(\mathbf{A}_u, u; \mathcal{C}_t)$ with flow-loss channel weights $(5, 3, 1)$ on root position, root rotation, and head pose alongside the endpoint and Look auxiliary losses in Sec.~\ref{sec:method_action}. Imitation pretraining (\emph{Pretrain}) runs for $200$ epochs on $423{,}827$ Nymeria-Plus windows with $0.3$ past-motion dropout (applied during \emph{Pretrain} only) and gradient clip $1.0$; inference uses $30$ reverse-Euler integration steps on \emph{Nymeria} and $20$ steps on long-horizon \emph{Social-MP3D} to reduce evaluation cost across multi-hundred-step episodes.

\noindent\textbf{Hard-sample filtering.}
Unfiltered walking videos are dominated by open corridors where straight-line progress toward $\mathbf{g}_t$ already succeeds, biasing imitation toward straight paths and diluting RL group advantages on easy scenes (Sec.~\ref{sec:suppl_grpo_rewards}). We curate collision-prone hard windows on registered Nymeria-Plus clips by testing linear 3D root interpolation from $\mathbf{p}^r_t$ to the $2.0$\,s endpoint $\mathbf{g}_t$: a window is selected when straight-line motion from $\mathbf{p}^r_t$ to $\mathbf{g}_t$ violates static clearance ($<0.25$\,m cylinder radius) or peer-human clearance ($<0.50$\,m center spacing) whereas the recorded human trajectory detours around the obstacle (Sec.~\ref{sec:suppl_impl_astra}). Scene-disjoint splitting yields $1{,}458$ train, $183$ validation, and $126$ test hard windows (\emph{Nymeria Unseen} combines these $126$ hard test windows with $303$ additional unseen test windows for $429$ evaluation windows total).

\noindent\textbf{Hard-sample fine-tuning} (\emph{Finetune w/ hard samples})\textbf{.}
Each action model is fine-tuned from its \emph{Pretrain} model on the $1{,}458$ hard training windows (Table~\ref{tab:suppl_hyperparams}) with four settings: (1) recorded-camera RGB visual tokens preserve real-world feature alignment before simulation post-training; (2) past-motion dropout is disabled ($0.0$) so all $5$ latest poses inform tight obstacle negotiation; (3) Look controls are zeroed during fine-tuning so adaptation focuses on static and human obstacle avoidance; and (4) closed-loop Habitat evaluation on the $183$-window validation split ($8$ stochastic rollouts per window) selects the best model (by CF-SR) after convergence.

\begin{table*}[!t]
\centering
\setcounter{savedsuppltable}{\value{table}}
\setcounter{table}{\value{supplalg}}
\renewcommand{\thetable}{S\arabic{table}}
\renewcommand{\theHtable}{supp.alg.\arabic{table}}
\captionsetup{name=Algorithm}
\caption{\textbf{Offline Nymeria-Plus Habitat scene assembly, appearance fitting, and verification} (Sec.~\ref{sec:method_posttraining}). Rigid coordinate registration and PEAR avatar retargeting supply the scene geometry and motion; OpenAI GPT-6 Astra~\citep{openai2026gpt6astra} selects scene and avatar appearance presets (with optional bounded obstacle alignment where needed), followed by clearance, navmesh, and replay verification.}
\label{alg:suppl_astra}
\setcounter{supplalg}{\value{table}}
\setcounter{table}{\value{savedsuppltable}}
\renewcommand{\theHtable}{supp.\arabic{table}}
\small
\setlength{\tabcolsep}{6pt}
\renewcommand{\arraystretch}{1.18}
\begin{tabular*}{\textwidth}{@{\extracolsep{\fill}}r p{0.93\textwidth}@{}}
\toprule
\multicolumn{2}{@{}p{\textwidth}@{}}{\textbf{Inputs:} Recorded RGB frames, head/camera calibration, SLAM wearer/peer trajectories, upstream stage/object geometry, humanoid avatar catalog, and $10$\,Hz PEAR body poses.} \\
\addlinespace[2pt]
\multicolumn{2}{@{}p{\textwidth}@{}}{\textbf{Output:} Assembled Habitat scene with verified clearance, navmesh, and trajectory-replay status, or Reject.} \\
\midrule
\multicolumn{2}{@{}l}{\textbf{Stage 1: Deterministic Geometry Registration, Camera Alignment, and Avatar Placement}} \\
1: & Load upstream stage/object geometry (released object meshes where available, with bounding-box collision fallbacks otherwise), apply the rigid world-to-Habitat coordinate transform, and reconstruct $1{,}024{\times}1{,}024$ pinhole cameras (${\approx}92.86^{\circ}$ HFOV) at the source frames. \\
2: & Map unmodified wearer and peer root trajectories into Habitat (deriving peer root heading from track motion) and retarget $10$\,Hz PEAR-estimated $21$-joint local SMPL-X rotations onto $8$ rigged humanoid avatars per rendered frame. \\
\addlinespace[3pt]
\multicolumn{2}{@{}l}{\textbf{Stage 2A: Offline GPT-6 Astra Appearance Selection}} \\
3: & Render $9$ frame-aligned recorded-vs.-Habitat comparison views and query GPT-6 Astra over a discrete catalog of $32$ appearance presets ($8$ avatar appearance palettes $\times 4$ global stage lighting/material tints: neutral, warm, cool, and dim, plus a reject option). \\
4: & \textbf{if} the fit is rejected \textbf{then return Reject}; otherwise apply the selected avatar palette and global stage tint while keeping scene geometry, cameras, and trajectories fixed. \\
\addlinespace[3pt]
\multicolumn{2}{@{}l}{\textbf{Stage 2B: Optional Bounded Obstacle Alignment}} \\
5: & When static clutter requires alignment adjustment, apply predefined bounded rigid obstacle translations ($\le 0.25$\,m) that preserve recorded trajectories and scene layout, subject to clearance and replay verification. \\
\addlinespace[3pt]
\multicolumn{2}{@{}l}{\textbf{Stage 3: Clearance, Navmesh, and Replay Verification}} \\
6: & Check wearer--static cylinder clearance ($\ge 0.25$\,m), same-floor wearer--peer center spacing ($\ge 0.50$\,m), shared connected navmesh reachability ($0.25$\,m radius, $1.5$\,m height, $0.0125$\,m cells) across start, goal, and replay positions, and unchanged-trajectory replay in Habitat. \\
\bottomrule
\end{tabular*}
\end{table*}

\subsection{Intent-Based Retargeting and Robot Control}
\label{sec:suppl_impl_control}
At each control step (Sec.~\ref{sec:method_control}), our tracker prepends the realized root position to the planned root path in $\hat{\mathbf{A}}_{t+1:t+H}$ and advances monotonically in arc length ($0.35$\,m search window, $0.15$\,m look-ahead, $0.20$\,m goal arrival threshold) to issue mutually exclusive discrete actions (\emph{Turn Left/Right} $\le 0.25$\,rad/step, \emph{Forward} $\le 0.20$\,m/step, \emph{Stop}), waiting at the goal if a Look deadline remains pending. Because in-place heading turns, \emph{Acquire}/\emph{Hold} Look pauses, and forward steps execute as separate discrete actions, traversing a $2.0$\,s ($H=20$ waypoint) planned trajectory typically requires $>20$ discrete actions and is bounded by an $80$-step episode timeout on \emph{Nymeria Unseen}. Under \emph{Acquire}/\emph{Hold} scheduling on rigid-head embodiments (all closed-loop evaluations), each active request $\mathbf{c}_t = (\mathbf{d}_t, \delta_t)$ schedules root turns directly from $\mathbf{d}_t$ and $\delta_t$ (without gating on predicted head--root yaw gap): sorted by $\delta_t$, for remaining steps $r$ and wrapped root yaw error $e$ to $\mathbf{d}_t$, the controller locks bounded $\pm 0.25$\,rad in-place turns with zero translation through $t + \delta_t$ whenever waiting one step would forfeit reachability ($|e| > 0.25(r - 1)$), the navigation turn would forfeit reachability, or $r = 1$ ($0.25$\,rad $\approx 14.3^{\circ}$). When safe FMM fallback~\citep{fmm} is enabled, the controller switches to a causal depth-map FMM route waypoint only when the predicted look-ahead point is obstructed or strays $>0.30$\,m outside the safe corridor, disabling fallback after $3$ stalled steps ($<0.005$\,m motion); active Look turns retain priority.

\noindent\textbf{Animating Unitree G1 walking from root--head predictions.}
To animate Unitree G1 walking from $12$-D root--head predictions in our simulated G1 demo videos on real-world Aria captures (Sec.~\ref{sec:suppl_real_demo}), we synchronize a recorded SONIC~\citep{luo2026sonic} leg-motion cycle to the executed planar trajectory: (1) the controller executes the predicted route and Look turns and records planar root states $(x, z, \psi)$; (2) from an earlier $50$\,Hz SONIC + MuJoCo rollout, we extract one drift-removed, centered contact-to-contact cycle over the $12$ leg joints ($3$ hip, $1$ knee, $2$ ankle per leg); (3) gait phase advances with distance traveled ($0.52$\,m stride, plus a small turn advance) while joint amplitude scales with translation/turning speed and shrinks during pivots; and (4) leg offsets are applied kinematically around the nominal Unitree G1~\citep{unitree2024g1} pose in Habitat with sole-geometry vertical grounding.

\subsection{Real-to-Sim Scene Construction and Post-Training}
\label{sec:suppl_impl_astra}
\noindent\textbf{Offline Nymeria-Plus scene construction, GPT-6 Astra appearance fitting, and verification (Algorithm~\ref{alg:suppl_astra}).}
Scene construction and appearance fitting on Nymeria-Plus~\citep{detone2026nymeriaplus} (Sec.~\ref{sec:method_posttraining}) are performed offline in Habitat~\citep{Puig2023Habitat3A} (new Aria demo captures use the separate COLMAP + OpenMVS reconstruction in Sec.~\ref{sec:suppl_real_demo}). Deterministic assembly loads upstream stage and object geometry (using released object meshes where available and bounding-box collision fallbacks otherwise), applies the rigid world-to-Habitat registration, and reconstructs $1{,}024 \times 1{,}024$ pinhole RGB/depth cameras (${\approx}92.86^{\circ}$ HFOV) from recorded head/camera calibration at the source frames. Recorded wearer and peer-root trajectories are replayed without modification (with peer root heading derived from track motion), while $10$\,Hz PEAR~\citep{Wu2026PEARPE}-estimated $21$-joint local SMPL-X rotations from person crops are retargeted onto $8$ rigged humanoid avatars per rendered frame. For RGB appearance fitting, OpenAI GPT-6 Astra~\citep{openai2026gpt6astra} compares $9$ frame-aligned recorded and rendered views against the humanoid avatar catalog and scene metadata, selecting from $32$ discrete appearance presets ($8$ avatar appearance palettes $\times 4$ global stage lighting/material tints: neutral, warm, cool, and dim) or rejecting poorly matched fits; this step leaves scene geometry, camera calibration, and recorded trajectories unchanged and does not synthesize textures or motion. Where static clutter requires alignment adjustment, a separate optional step applies predefined bounded rigid obstacle translations ($\le 0.25$\,m) while preserving recorded trajectories. Finally, static clearance, peer spacing, connected-navmesh reachability, and unchanged-trajectory replay checks (Algorithm~\ref{alg:suppl_astra}, Stage~3) verify collision-free scenes (while uncertified episodes retain their recorded verification status), and all evaluated methods share the identical frozen scene assets on \emph{Nymeria Unseen}.

\noindent\textbf{Group-relative optimization} (\emph{Post-train})\textbf{.}
Starting from the hard-sample fine-tuned policy on the $1{,}458$ hard training clips, Flow-GRPO~\citep{liu2025flow} runs for $5{,}000$ updates using speech-gated Look controls $\mathbf{c}_t$ from the frozen interaction module (Table~\ref{tab:suppl_hyperparams}). Each update samples $8$ stochastic reverse-flow trajectories per clip ($30$ steps, noise scale $\sigma = 0.3$), executes them in Habitat to assign terminal rewards $R_i \in \{-6, -1, +6\}$ (Sec.~\ref{sec:method_posttraining}), retains $8$-rollout groups with nonzero reward variance, and updates on $6$ denoising steps with ratio clip $[0.95, 1.05]$, KL weight $0.02$, and gradient clip $0.2$. Closed-loop Habitat validation ($8$ rollouts per clip) selects the best policy across updates (by CF-SR).

\section{Details of Evaluations}
\label{sec:suppl_eval_details}

\subsection{Execution Protocols}
\label{sec:suppl_eval_checkpoints}

Across all modules, training stages, and ablations, models are trained until convergence and selected on their respective validation splits (Table~\ref{tab:suppl_hyperparams}). Look-controlled evaluations (Sec.~\ref{sec:exp_navigation}) supply shared reference Look commands $\mathbf{c}_t$ to all methods, whereas audio-driven navigation (Sec.~\ref{sec:exp_int_nav}) uses interaction-module gaze predictions; \emph{w/o timed Look} and \emph{No Look} disable both $\mathbf{c}_t$ conditioning and \emph{Acquire}/\emph{Hold} turns:
\begin{itemize}
    \item \textbf{Nymeria Unseen Look-controlled navigation (Secs.~\ref{sec:exp_navigation}, \ref{sec:exp_ablation}; Table~\ref{tab:appearance_ablation}):} Evaluates \emph{Pretrain} $\to$ \emph{Finetune w/ hard samples} ($48.89\%$ Real / $46.59\%$ Sim SR without fallback in Sec.~\ref{sec:exp_ablation}) $\to$ \emph{Post-train}. From a $2.0$\,s ($T=20$) Habitat-rendered history at $t=0$ across $429$ unseen windows ($126$ hard $+$ $303$ additional across $42$ scenes $\times 8$ draws, $30$ integration steps, $80$-step $10$\,Hz limit, $65$ windows with supplied reference Look commands per Sec.~\ref{sec:method_action}), \emph{RoboLINE} with safe FMM fallback achieves $58.97\%$ / $59.03 \pm 1.25\%$ SR ($\Delta\text{SR} = +0.06$), $57.40\%$ / $57.69 \pm 1.11\%$ CF-SR ($\Delta\text{CF-SR} = +0.29$), and $57.53\%$ / $57.60 \pm 1.22\%$ SPL without / with timed Look ($54.87 \pm 0.88\%$ SR and $53.38 \pm 0.89\%$ CF-SR without fallback). Across all $3{,}432$ rollouts ($59{,}781$ steps), FMM overrides $23.95\%$ of steps ($18.10\%$ heading alignment, $5.85\%$ forward). \emph{A*} and \emph{SocialNav-Map} plan on the causal $20$-frame depth map, \emph{ORCA} adds observed human states, and \emph{Falcon} runs its standalone depth PPO policy under identical step limits and \emph{Acquire}/\emph{Hold} turns.
    \item \textbf{Audio-driven navigation on Nymeria Unseen (Sec.~\ref{sec:exp_int_nav}; Table~\ref{tab:suppl_grpo_rewards}):} Pairs the post-trained policy zero-shot with the RL-R CHAT interaction module on an active-speech subset ($66$ episodes $\times 8$ draws, $30$ integration steps) without safe FMM fallback, forecasting Look controls from the $10.0$\,s audio prefix up to $t=0$ (Sec.~\ref{sec:conclusion}); the $+4.73$ SR gain from \emph{No Look} ($47.92\%$) to \emph{Pred.\ gaze} ($52.65\%$; $54.55\%$ with \emph{GT person}) reflects Look-conditioned planning together with the initial \emph{Acquire}/\emph{Hold} turn pause.
    \item \textbf{Social-MP3D Zero-shot (Sec.~\ref{sec:exp_navigation}):} Evaluates the audio-free policy ($62.11$\,M parameters, $20$ integration steps) across $283$ episodes $\times 3$ pedestrian seeds $\times 2$ frozen route-derived Look schedules $\times 8$ draws ($13{,}584$ rollouts; $53.47 \pm 0.40\%$ / $52.08 \pm 2.99\%$ SR without / with Look). Habitat~3.0 physics and $30$\,Hz causal FMM safety checks run for up to $500$ steps while re-querying perception and the policy every $0.1$\,s ($10$\,Hz simulated time) on live ORCA pedestrians (admitting each Look $0.5$\,s / $15$ steps before deadline).
\end{itemize}

\begin{table*}[!t]
\centering
\caption{\textbf{Comparison of SR and strict collision-free CF-SR on Nymeria Unseen (\%).} \emph{SR} requires reaching within $<0.20$\,m of $\mathbf{g}_t$ without any human collision (matching Sec.~\ref{sec:exp_navigation} of the main paper); strict \emph{CF-SR} additionally excludes static contact through arrival ($\Delta\text{SR} = \text{SR}_{\text{w/ Look}} - \text{SR}_{\text{w/o Look}}$; $\Delta\text{CF-SR} = \text{CF-SR}_{\text{w/ Look}} - \text{CF-SR}_{\text{w/o Look}}$). Best and second-best per column are \textbf{bold} and \underline{underlined}.}
\label{tab:suppl_cfsr}
\small
\setlength{\tabcolsep}{6pt}
\renewcommand{\arraystretch}{1.16}
\begin{tabular*}{\textwidth}{@{\extracolsep{\fill}}lcccccc@{}}
\toprule
& \multicolumn{3}{c}{SR (zero human collision, \%)} & \multicolumn{3}{c}{CF-SR (zero human or static contact, \%)} \\
\cmidrule(lr){2-4}\cmidrule(l){5-7}
Method & w/o timed Look & w/ timed Look & $\Delta$SR $\uparrow$ & w/o timed Look & w/ timed Look & $\Delta$CF-SR $\uparrow$ \\
\midrule
ORCA~\citep{orca} & $22.38$ & $21.91$ & $-0.47$ & $21.45$ & $20.98$ & $-0.47$ \\
A*~\citep{astar} & $27.27$ & $26.57$ & $-0.70$ & $26.34$ & $25.64$ & $-0.70$ \\
Falcon~\citep{falcon} & $30.94$ & $29.57$ & $-1.37$ & $28.58$ & $27.36$ & $-1.22$ \\
SocialNav-Map~\citep{zhang2025socialnav} & $\underline{50.58}$ & $\underline{49.42}$ & $-1.16$ & $\underline{49.65}$ & $\underline{48.48}$ & $-1.17$ \\
RoboLINE (Ours) & $\mathbf{58.97}$ & $\mathbf{59.03}$ & $\mathbf{+0.06}$ & $\mathbf{57.40}$ & $\mathbf{57.69}$ & $\mathbf{+0.29}$ \\
\bottomrule
\end{tabular*}
\vspace{-2mm}
\end{table*}

\subsection{Viewpoint and Embodiment Setup on Social-MP3D Zero-Shot}
\label{sec:suppl_eval_viewdiff}
On \emph{Social-MP3D Zero-shot}, all methods share the same $283$ start/goal pairs, pedestrian seeds, $30$\,Hz discrete action limits, and frozen timed Look schedules per seed (sampled once along reference routes from pedestrians within $1.2$--$3.7$\,m and a $60^{\circ}$ field of view). To avoid out-of-distribution viewpoint distortion, each policy observes from its native training camera setup:
\begin{itemize}
    \item \textbf{Falcon~\citep{falcon}:} Trained on Boston Dynamics Spot in Habitat~3.0~\citep{Puig2023Habitat3A} without forced root-turn pauses, \emph{Falcon} uses its Spot jaw depth camera ($256 \times 256$, $90^{\circ}$ HFOV, ${\approx}0.72$\,m height, ${\approx}0.52$\,m forward of the root) without external FMM fallback.
    \item \textbf{RoboLINE (Ours) and SocialNav-Map~\citep{zhang2025socialnav}:} Trained on human egocentric video, \emph{RoboLINE} (with its $30$\,Hz causal FMM safety check) and map-based \emph{SocialNav-Map} share the identical head-height pinhole RGB-D camera ($1{,}024 \times 1{,}024$, ${\approx}1.51$--$1.55$\,m height with ${\approx}16^{\circ}$ downward pitch matching Nymeria-Plus).
\end{itemize}
Comparative rankings on \emph{Social-MP3D Zero-shot} (Sec.~\ref{sec:exp_navigation}) apply to this unified $283$-episode interaction-eligible protocol under native training cameras and shared \emph{Acquire}/\emph{Hold} root turns: under \emph{w/o timed Look}, \emph{RoboLINE} ($53.47 \pm 0.40\%$ SR) and \emph{SocialNav-Map} ($52.89 \pm 0.88\%$ SR) perform comparably ($+0.58$ points, within seed--schedule variance), whereas under \emph{w/ timed Look} \emph{SocialNav-Map} drops $-6.66$ SR despite sharing the exact same camera while \emph{RoboLINE} drops only $-1.39$ SR ($52.08\%$ vs.\ $46.23\%$, $+5.85$ points).

\subsection{Details of Metrics}
\label{sec:suppl_eval_metrics}
\noindent\textbf{Success Rate (SR) and Collision-Free Success Rate (CF-SR).}
Across both \emph{Nymeria Unseen} and \emph{Social-MP3D Zero-shot} (Sec.~\ref{sec:exp_navigation}), \textbf{SR} follows the standard \emph{Social-MP3D} social-navigation protocol~\citep{falcon}: reaching within $<0.20$\,m geodesic distance of $\mathbf{g}_t$ within the step limit ($80$ steps on \emph{Nymeria Unseen}; $500$ steps on \emph{Social-MP3D}) without any human collision. Meanwhile, during Flow-GRPO post-training (Sec.~\ref{sec:method_posttraining}) and validation model selection, both static and human contacts terminate the rollout and incur the $-6$ collision penalty. On \emph{Nymeria Unseen}, where any human or static contact immediately terminates the rollout, we also report strict \textbf{CF-SR} in Table~\ref{tab:suppl_cfsr}, which additionally excludes static contact on the final arrival step ($46$ of $3{,}432$ rollouts for \emph{RoboLINE}). All main-paper rankings and timed-Look conclusions hold identically under strict \textbf{CF-SR}: \emph{RoboLINE} leads all baselines both without ($57.40\%$) and with timed Look ($57.69\%$ vs.\ $48.48\%$ for \emph{SocialNav-Map}, $+9.21$ points; $53.38 \pm 0.89\%$ even without fallback) and improves under timed Look ($\Delta\text{CF-SR} = +0.29$), whereas all baselines degrade ($-0.47$ to $-1.22$). Standard \emph{Social-MP3D} evaluators log human collisions only, so CF-SR is reported on \emph{Nymeria Unseen}.

\begin{figure*}[!t]
    \centering
    \includegraphics[width=1.0\textwidth]{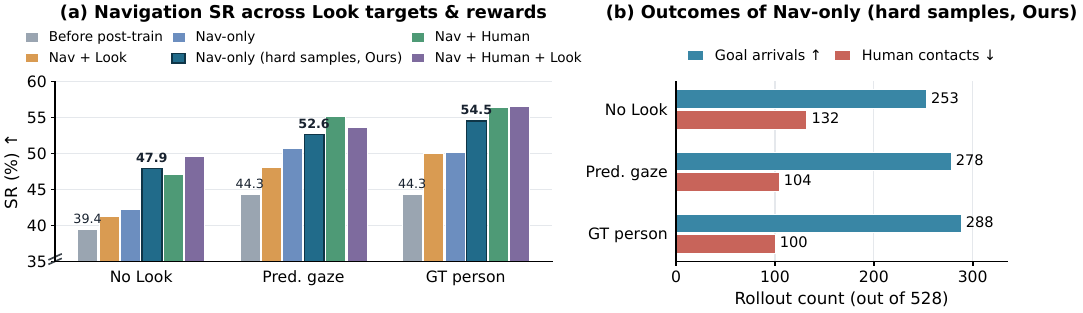}
    \vspace{-2mm}
    \caption{\textbf{Post-training reward and Look-target trends on Nymeria Unseen} (from Table~\ref{tab:suppl_grpo_rewards}, without safe FMM fallback). \textbf{(a)} Navigation \emph{SR} across Look targets (\emph{No Look}, forecasted \emph{Pred.\ gaze}, and oracle \emph{GT person}) for different post-training setups. \textbf{(b)} Goal arrivals and human collisions across $528$ rollouts ($8$ draws per episode) for \emph{Nav-only (hard samples, Ours)}.}
    \label{fig:suppl_grpo_trends}
    \vspace{-2.5mm}
\end{figure*}

\begin{table*}[!t]
\centering
\caption{\textbf{Post-training variants, training splits, and reward terms} (Sec.~\ref{sec:suppl_grpo_rewards}). \emph{Hard} uses the $1{,}458$ collision-prone hard clips; \emph{Combined} uses $2{,}839$ clips ($1{,}458$ hard $+$ $1{,}381$ unobstructed interaction). \emph{Arrival} ($+6$), \emph{Non-arrival} ($-1$), and \emph{Collision} ($-6$) are the terminal outcomes in Sec.~\ref{sec:method_posttraining}; on collision-free rollouts, \emph{Human} ($+0.5$) rewards root yaw within $30^{\circ}$ of an active simulator avatar within $30^{\circ}$ of the Look direction in steps $1$--$5$, and \emph{Look} (up to $+0.5$) rewards the fraction of $+0.25$\,s/$+0.5$\,s Look deadlines met within $15^{\circ}$.}
\label{tab:suppl_reward_spec}
\small
\setlength{\tabcolsep}{5pt}
\renewcommand{\arraystretch}{1.08}
\begin{tabular*}{\textwidth}{@{\extracolsep{\fill}}lll@{}}
\toprule
Post-training variant & Training Split & Reward \\
\midrule
Before post-train & Hard ($1{,}458$) & -- \\
Nav-only (hard samples, \textbf{Ours}) & Hard ($1{,}458$) & Arrival $+6$, Non-arrival $-1$, Collision $-6$ \\
Nav-only & Combined ($2{,}839$) & Arrival $+6$, Non-arrival $-1$, Collision $-6$ \\
Nav + Human & Combined ($2{,}839$) & Arrival $+6$, Non-arrival $-1$, Collision $-6$, Human $+0.5$ \\
Nav + Look & Combined ($2{,}839$) & Arrival $+6$, Non-arrival $-1$, Collision $-6$, Look $+0.5$ \\
Nav + Human + Look & Combined ($2{,}839$) & Arrival $+6$, Non-arrival $-1$, Collision $-6$, Human $+0.5$, Look $+0.5$ \\
\bottomrule
\end{tabular*}
\vspace{-2mm}
\end{table*}

\noindent\textbf{SPL and $\Delta\text{SR}$.}
Over $N$ rollouts with success indicator $S_i \in \{0, 1\}$, shortest-path geodesic distance $\ell_i^*$, and executed horizontal path length $p_i$, $\text{SPL} = \frac{1}{N}\sum_{i=1}^N S_i \cdot \min(1,\, \ell_i^* / \max(\ell_i^*, p_i, 10^{-8}))$. $\Delta\text{SR} = \text{SR}_{\text{w/ Look}} - \text{SR}_{\text{w/o Look}}$ (Sec.~\ref{sec:exp_navigation}) measures robustness to scheduled Look turns.

\noindent\textbf{Gaze accuracy (Gaze) and Active-Speaker F1 (AS F1).}
On RL-R CHAT (Secs.~\ref{sec:exp_datasets} and \ref{sec:exp_int_nav}), \emph{Gaze} measures circular $15^{\circ}$ yaw-bin accuracy over the historical steps (\emph{Perception}) and $+0.25$/$+0.5$\,s forecasts (\emph{Forecast}). In this evaluation, \emph{Track} enables person-track gaze grounding (Sec.~\ref{sec:method_interaction}), whereas \emph{AS F1} spatially matches upstream SceneBind external speech slots (confidence $\ge 0.5$, non-wearer role) to observed human tracks (yielding the shared $67.04\%$ \emph{AS F1} across \emph{Ours}, \emph{w/o transcription}, and \emph{Full}, vs.\ $63.62\%$ for \emph{SELDnet}~\citep{seld} under the same track matching).

\begin{table*}[!t]
\centering
\caption{\textbf{Post-training strategy and reward ablation on Nymeria Unseen (\%)} (mean $\pm$ std over $8$ draws without safe FMM fallback; expanding Sec.~\ref{sec:exp_int_nav} of the main paper, with variant definitions in Table~\ref{tab:suppl_reward_spec}). \emph{SR} measures goal arrival without human collision, and \emph{Human@$15^\circ$} / \emph{Target@$15^\circ$} measure horizontal root-yaw alignment within $15^\circ$ of the external speaker (in steps $1$--$5$) / requested Look direction $\mathbf{d}_t$ (at deadline; \emph{GT person} selects the ground-truth person angularly closest to the predicted gaze ray).}
\label{tab:suppl_grpo_rewards}
\small
\setlength{\tabcolsep}{5pt}
\renewcommand{\arraystretch}{1.04}
\begin{tabular*}{\textwidth}{@{\extracolsep{\fill}}llccc@{}}
\toprule
Look target & Post-training variant & SR $\uparrow$ & Human@$15^\circ$ $\uparrow$ & Target@$15^\circ$ $\uparrow$ \\
\midrule
No Look & Before post-train & $39.39\pm5.61$ & $41.59\pm2.65$ & $37.05\pm1.26$ \\
 & Nav-only (hard samples, \textbf{Ours}) & $47.92\pm2.91$ & $38.18\pm1.94$ & $34.49\pm1.96$ \\
 & Nav-only & $42.23\pm3.48$ & $44.55\pm2.75$ & $\mathbf{37.95\pm1.72}$ \\
 & Nav + Human & $47.16\pm2.62$ & $36.82\pm3.60$ & $37.28\pm2.69$ \\
 & Nav + Look & $41.29\pm3.21$ & $\mathbf{45.23\pm2.47}$ & $\mathbf{37.95\pm1.85}$ \\
 & Nav + Human + Look & $\mathbf{49.62\pm4.56}$ & $38.18\pm2.75$ & $35.83\pm2.41$ \\
\midrule
Pred.\ gaze & Before post-train & $44.32\pm4.11$ & $63.41\pm1.80$ & $85.27\pm0.48$ \\
 & Nav-only (hard samples, \textbf{Ours}) & $52.65\pm2.25$ & $64.32\pm0.94$ & $85.49\pm0.41$ \\
 & Nav-only & $50.76\pm2.81$ & $64.55\pm0.97$ & $\mathbf{85.71\pm0.00}$ \\
 & Nav + Human & $\mathbf{55.11\pm3.43}$ & $63.86\pm1.80$ & $85.38\pm0.46$ \\
 & Nav + Look & $48.11\pm3.86$ & $\mathbf{65.45\pm0.00}$ & $\mathbf{85.71\pm0.00}$ \\
 & Nav + Human + Look & $53.60\pm2.91$ & $63.64\pm0.97$ & $\mathbf{85.71\pm0.00}$ \\
\midrule
GT person & Before post-train & $44.32\pm4.56$ & $87.27\pm1.37$ & $\mathbf{79.46\pm0.00}$ \\
 & Nav-only (hard samples, \textbf{Ours}) & $54.55\pm2.69$ & $86.59\pm0.94$ & $\mathbf{79.46\pm0.00}$ \\
 & Nav-only & $50.19\pm2.62$ & $\mathbf{87.73\pm0.84}$ & $\mathbf{79.46\pm0.00}$ \\
 & Nav + Human & $56.44\pm3.21$ & $86.36\pm0.97$ & $\mathbf{79.46\pm0.00}$ \\
 & Nav + Look & $50.00\pm3.44$ & $87.05\pm0.64$ & $\mathbf{79.46\pm0.00}$ \\
 & Nav + Human + Look & $\mathbf{56.63\pm2.91}$ & $87.05\pm0.64$ & $\mathbf{79.46\pm0.00}$ \\
\bottomrule
\end{tabular*}
\vspace{-2.5mm}
\end{table*}

\noindent\textbf{Speaker and Look alignment (Human@$15^{\circ}$, Target@$15^{\circ}$).}
For audio-driven navigation on \emph{Nymeria Unseen} (Sec.~\ref{sec:exp_int_nav}; Table~\ref{tab:suppl_grpo_rewards}; evaluated on active-speech episodes, as audio-free baselines do not process audio or report \emph{Human@$15^{\circ}$}), \emph{Human@$15^{\circ}$} measures the percentage of external-speaker references where executed horizontal root yaw aligns within $15^{\circ}$ of the speaker's 3D bearing on any of steps $1$--$5$ ($0.5$\,s window), while \emph{Target@$15^{\circ}$} evaluates yaw alignment within $15^{\circ}$ of each mode's own commanded $\mathbf{d}_t$ at the exact deadline (steps $2$ and $5$; \emph{No Look} is scored passively against \emph{Pred.\ gaze} rays, and oracle \emph{GT person} selects the ground-truth person intersecting / angularly closest to the predicted gaze ray rather than by Euclidean distance). Because deterministic \emph{Acquire}/\emph{Hold} executes identical $0.25$\,rad/step in-place turns whenever $\mathbf{d}_t$ is reachable, \emph{Target@$15^{\circ}$} is largely controller-determined ($85.27\%$--$85.71\%$ for \emph{Pred.\ gaze}; $79.46\%$ for \emph{GT person}), and \emph{Pred.\ gaze} scores higher on \emph{Target@$15^{\circ}$} ($85.49\%$) than \emph{GT person} ($79.46\%$) because eye-gaze rays deviate less from initial forward heading than full 3D person bearings, whereas \emph{Human@$15^{\circ}$} directly reflects speaker orientation ($64.32\%$ for \emph{Pred.\ gaze} and $86.59\%$ for \emph{GT person}, vs.\ $38.18\%$ without Look).

\noindent\textbf{ADE, FDE, and uncertainty ($\pm$).}
In Table~\ref{tab:appearance_ablation} ($55{,}937$ held-out $2$\,s clips), \textbf{ADE} and \textbf{FDE} measure mean Euclidean 3D reconstruction error (cm) over all valid frames and the final valid frame of dynamic tracks relative to UniDepthV2 3D targets. Stochastic policy results on \emph{Nymeria Unseen} report mean $\pm$ std across $8$ independent rollout draws, and on \emph{Social-MP3D Zero-shot} all methods report mean $\pm$ std across the $3 \times 2$ seed--schedule settings.

\section{Additional Quantitative Results}
\label{sec:suppl_additional_results}

\subsection{Post-Training Strategy and Reward Design}
\label{sec:suppl_grpo_rewards}
\noindent\textbf{Setup.}
Table~\ref{tab:suppl_reward_spec} specifies the training splits and reward terms for each post-training setup evaluated in Fig.~\ref{fig:suppl_grpo_trends} and Table~\ref{tab:suppl_grpo_rewards}. Starting from the fine-tuned policy (\emph{Before post-train}), each Flow-GRPO~\citep{liu2025flow} variant is trained to convergence and selected on the Habitat validation split (by CF-SR).

\noindent\textbf{Hard-sample post-training avoids advantage dilution.}
Comparing training splits under identical terminal navigation rewards (Sec.~\ref{sec:method_posttraining}), \emph{Nav-only (hard samples, Ours)} on \emph{Hard} ($1{,}458$) outperforms \emph{Nav-only} on \emph{Combined} ($2{,}839$) by $+5.69$, $+1.89$, and $+4.36$ SR points across \emph{No Look}, \emph{Pred.\ gaze}, and \emph{GT person} (Fig.~\ref{fig:suppl_grpo_trends}(a)), as focusing RL updates on collision-prone encounters prevents easy unobstructed clips from diluting group advantages.

\noindent\textbf{Look execution and within-Combined auxiliary rewards.}
Fig.~\ref{fig:suppl_grpo_trends} and Table~\ref{tab:suppl_grpo_rewards} separate three effects across Look modes and the \emph{Combined}-split reward variants. First, for \emph{Nav-only (hard samples, Ours)}, enabling \emph{Pred.\ gaze} (\emph{GT person}) raises goal arrivals from $253 \to 278$ ($288$) and cuts human collisions from $132 \to 104$ ($100$) across $528$ rollouts (Fig.~\ref{fig:suppl_grpo_trends}(b)), as Look-conditioned trajectory generation at $t=0$ coordinates with initial \emph{Acquire}/\emph{Hold} turn pauses while moving pedestrians clear the path. Second, within \emph{Combined}, adding the \emph{Look} reward leaves controller-dominated \emph{Target@$15^{\circ}$} unchanged relative to \emph{Nav-only} ($85.71\%$; $85.38\%$--$85.71\%$ across all four \emph{Combined} rows under \emph{Pred.\ gaze}) and slightly lifts \emph{Human@$15^{\circ}$} at a modest SR cost. Third, adding the \emph{Human} reward (rewarding early root yaw within $30^{\circ}$ of an active simulator avatar within $30^{\circ}$ of the Look direction on collision-free rollouts) raises \emph{Combined}-split SR across all Look modes without improving passive \emph{Human@$15^{\circ}$} when Look turns are disabled. Because \emph{+ Human} requires privileged simulator avatar states during post-training, we adopt label-free \emph{Nav-only (hard samples, Ours)} as our default, gaining $+8.33$ to $+10.23$ SR points over \emph{Before post-train} from terminal navigation outcomes alone.

\begin{figure*}[!t]
    \centering
    \includegraphics[width=1.0\textwidth]{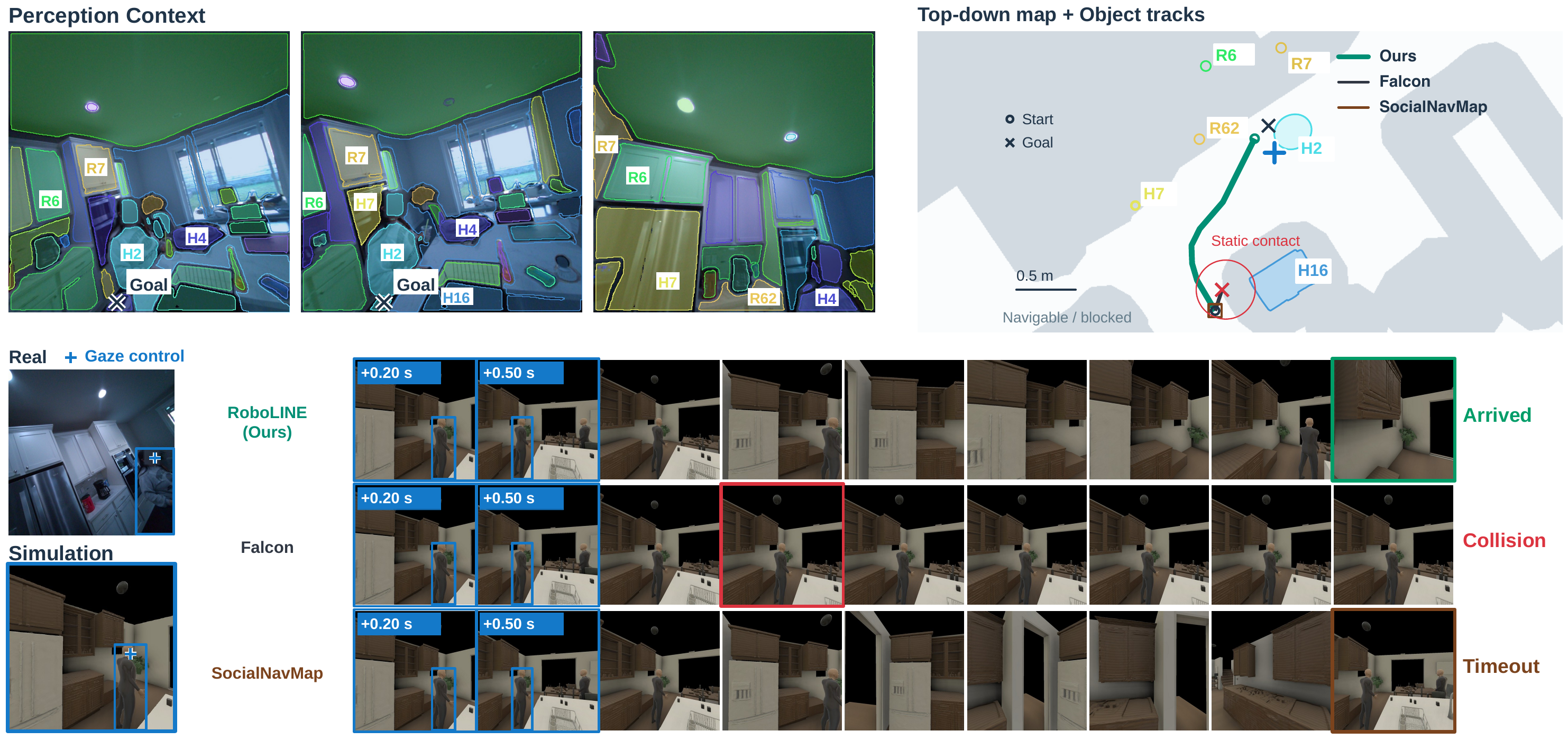}
    \vspace{-2mm}
    \caption{\textbf{Additional qualitative navigation in clutter on Nymeria Unseen} (complementing Sec.~\ref{sec:exp_navigation} of the main paper). \emph{Top:} recorded (\emph{Real}) and rendered (\emph{Simulation}) views, forecasted \emph{Gaze control}, and top-down navmesh showing static region tracks (\emph{R}), dynamic tracks (\emph{H}), trajectories (\emph{Ours}, \emph{Falcon}, \emph{SocialNavMap}), and \emph{Falcon}'s collision (\emph{Static contact}). \emph{Bottom:} rollout views (including $+0.20$\,s and $+0.50$\,s frames), where \emph{RoboLINE (Ours)} reaches the goal (\emph{Arrived}), \emph{Falcon} hits a nearby obstacle (\emph{Collision}), and \emph{SocialNav-Map} stalls until the step limit (\emph{Timeout}).}
\label{fig:qualitative_interaction_control}
\end{figure*}

\subsection{Appearance Reliance and Real-to-Sim Input Transfer}
\label{sec:suppl_appearance}
\begin{table}[!ht]
\centering
\caption{\textbf{Inference-time track appearance ablation} (Sec.~\ref{sec:exp_ablation}, without safe FMM fallback). \emph{Tokenizer} reports 3D dynamic-track reconstruction \emph{ADE} / \emph{FDE} (cm; $55{,}937$ held-out windows), and \emph{Action model} reports navigation \emph{SR} / \emph{SPL} (\%; $429$ \emph{Nymeria Unseen} windows $\times 8$ draws). \emph{Removed} disables track appearance; \emph{Swapped} permutes appearance across tracks (tokenizer) or substitutes appearance by track slot across domains (action model).}
\label{tab:appearance_ablation}
\small
\setlength{\tabcolsep}{2pt}
\begin{tabular*}{\columnwidth}{@{\extracolsep{\fill}}lcccc@{}}
\toprule
& \multicolumn{2}{c}{Tokenizer (cm)}
& \multicolumn{2}{c}{Action model (\%)} \\
\cmidrule(lr){2-3}\cmidrule(l){4-5}
Appearance
& ADE $\downarrow$ & FDE $\downarrow$
& SR $\uparrow$ & SPL $\uparrow$ \\
\midrule
Removed
& 20.75 & 20.04
& $43.65\pm1.17$ & $42.96\pm1.26$ \\
Swapped
& \underline{10.61} & \underline{12.23} & $\underline{45.25\pm0.54}$ & $\underline{44.50\pm0.54}$ \\
Original (Ours)
& \textbf{6.51} & \textbf{7.20}
& $\mathbf{48.89\pm1.53}$ & $\mathbf{48.07\pm1.47}$ \\
\bottomrule
\end{tabular*}
\vspace{-2mm}
\end{table}

\noindent\textbf{Inference-time appearance sensitivity and real-to-sim input consistency.}
Table~\ref{tab:appearance_ablation} evaluates inference-time appearance sensitivity on held-out tokenizer reconstruction ($55{,}937$ windows) and closed-loop navigation on the hard-sample fine-tuned policy ($429 \times 8$ rollouts; $48.89 \pm 1.53\%$ Real SR without fallback, Sec.~\ref{sec:exp_ablation}). Disabling appearance (\emph{Removed}) worsens 3D dynamic-track reconstruction ($6.51 \to 20.75$\,cm ADE, $7.20 \to 20.04$\,cm FDE) and lowers SR by $5.24$ points, while mismatching appearance (\emph{Swapped}: cross-track permutation for the tokenizer, or slot-wise cross-domain substitution for the action model) raises ADE to $10.61$\,cm and lowers SR by $3.64$ points, showing that both modules rely on entity-aligned appearance. Across recorded (\emph{Real}) vs.\ Habitat-rendered (\emph{Sim}) RGB histories (Sec.~\ref{sec:exp_ablation}), full-frame \emph{DINO} drops by $2.77$ SR points ($45.51\% \to 42.74\%$), our audio-free visual \emph{Tokenizer} narrows the domain gap to $0.29$ points ($46.12\% \to 45.83\%$), and our deployed multimodal \emph{Tokenizer + audio} representation exhibits a $2.30$-point gap ($48.89\% \to 46.59\%$) while achieving the highest absolute SR on both Real and Sim inputs.

\subsection{Runtime and Memory}
\label{sec:suppl_efficiency}
\begin{table}[!ht]
\centering
\caption{\textbf{Per-module inference latency and isolated peak allocated GPU memory} on a single NVIDIA H100 GPU (Sec.~\ref{sec:exp_ablation}). Visual feature extraction is reported per RGB frame; the visual tokenizer, interaction module, and conditional action module are reported per inference window ($2$\,s visual history, $10$\,s audio history, and $2$\,s predicted motion chunk).}
\label{tab:efficiency}
\small
\setlength{\tabcolsep}{3pt}
\renewcommand{\arraystretch}{1.04}
\begin{tabular*}{\columnwidth}{@{\extracolsep{\fill}}lcc@{}}
\toprule
Component & Mean Latency & Peak Alloc.\ Mem \\
\midrule
Visual feature extraction & $77.90$\,ms / frame & $8.69$\,GiB \\
Visual tokenizer & $4.45$\,ms & $0.14$\,GiB \\
Interaction module & $97.58$\,ms & $3.73$\,GiB \\
Conditional action module & $450.00$\,ms & $0.27$\,GiB \\
\bottomrule
\end{tabular*}
\end{table}

\noindent\textbf{H100 component latency and embedded memory budget.}
Table~\ref{tab:efficiency} reports isolated per-module GPU latency and peak allocated GPU memory measured on a single NVIDIA H100 80\,GB GPU. On H100, per-frame visual backbone extraction runs in $77.90$\,ms (${\sim}12.8$\,FPS, excluding 2D tracking and mask pooling, within a $100$\,ms/$10$\,Hz per-frame visual budget when caching the prior $19$ frames' mask features and rigidly transforming cached 3D track points into $\mathcal{F}_t$). With the prior $8$\,s of SceneBind features cached and the latest $2$\,s streamed at $4$\,Hz alongside one $10$\,s ASR pass, summing the isolated visual tokenizer ($4.45$\,ms) and interaction module ($97.58$\,ms) timings on H100, while the conditional action module requires $450.00$\,ms per $2.0$\,s ($20$-step) trajectory chunk. Regarding memory footprint, our learned tokenizer ($0.14$\,GiB) and action module ($0.27$\,GiB) allocate ${\approx}0.41$\,GiB combined, and summing isolated H100 component peak allocations with frozen visual ($8.69$\,GiB) and audio--text--interaction ($3.73$\,GiB) backbones totals $12.83$\,GiB (${\sim}12.8$\,GiB), fitting within the nominal memory capacity of $16$\,GB Jetson Orin NX or $32$\,GB AGX Orin modules.

\section{Additional Qualitative Results}
\label{sec:suppl_qualitative}

\subsection{Navigation in Cluttered Scenes}
\label{sec:suppl_qual_nav}
\noindent\textbf{Entity-grounded trajectories clear narrow indoor clutter where baselines collide or stall.}
Complementing Sec.~\ref{sec:exp_navigation} of the main paper, Fig.~\ref{fig:qualitative_interaction_control} visualizes a cluttered kitchen scene on \emph{Nymeria Unseen}, showing multimodal perception and forecasted \emph{Gaze control} (top) alongside closed-loop navigation rollouts (bottom, including $+0.20$\,s and $+0.50$\,s frames). Using persistent 3D static region tracks (\emph{R}) and dynamic object tracks (\emph{H}) across the narrow passage, \emph{RoboLINE} steers cleanly around nearby movable objects (\emph{H}) and counters to reach \emph{Goal} (\emph{Arrived}), whereas \emph{Falcon} collides with static clutter (\emph{Static contact} / \emph{Collision}) and FMM-based \emph{SocialNav-Map} turns repeatedly near the start until the step limit (\emph{Timeout}).

\subsection{Conversational Gaze Forecasting}
\label{sec:suppl_qual_int}
\begin{figure}[!ht]
    \centering
    \includegraphics[width=1.0\columnwidth]{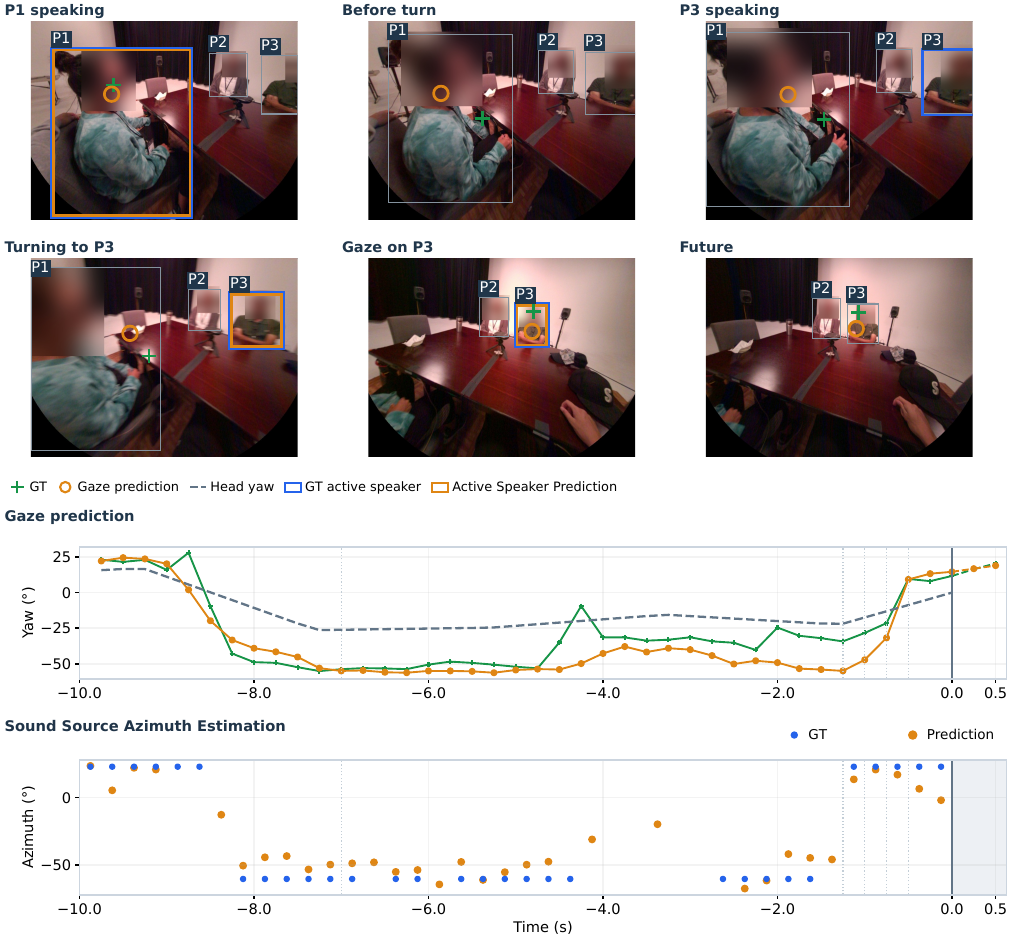}
    \vspace{-2mm}
    \caption{\textbf{Qualitative active-speaker detection and gaze forecasting on RL-R CHAT} (Sec.~\ref{sec:exp_int_nav}). \emph{Top:} egocentric frames during a speaker transition from participant \emph{P1} to \emph{P3}, showing detected person boxes (solid: predicted active speaker), ground-truth gaze ($+$), and predicted gaze ($\circ$). \emph{Bottom:} $10$\,s history and $+0.5$\,s forecast of gaze yaw vs.\ observed head yaw (\emph{upper}) and external sound-source azimuth (\emph{lower}; reference speaker and azimuth tracks labeled \emph{GT} in the plot).}
\label{fig:interaction_vis}
\end{figure}
\noindent\textbf{Multimodal cues anticipate gaze shifts ahead of physical head rotation.}
Fig.~\ref{fig:interaction_vis} illustrates multi-party turn-taking on RL-R CHAT~\citep{rlr-chat}. As speech shifts from \emph{P1} to \emph{P3}, physical head yaw (dashed gray curve) lags behind rapid gaze and sound-source azimuth changes (\emph{P3 speaking} $\to$ \emph{Turning to P3} $\to$ \emph{Gaze on P3}), showing why holding current head orientation or instantaneous sound direction trails multimodal gaze forecasting with \emph{Person grounding}.

\section{Potential Negative Societal Impacts}
\label{sec:suppl_impacts}
Audiovisual interaction-aware navigation in shared human spaces entails two primary societal risks:

\noindent\textbf{Bystander privacy.}
Continuous RGB-D, microphone, and speech capture risk unconsented bystander recording. \emph{RoboLINE} runs locally on a single GPU over compact 3D entity tokens and rolling $\le 10$\,s causal audio--transcript buffers without persistent raw-stream storage or cloud streaming. Practical deployments should enforce opt-in consent, buffer eviction, and onboard face/voice redaction; all Project Aria captures were collected with participant consent and automated face blurring.

\noindent\textbf{Physical safety around humans.}
Mispredictions under occlusion or reverberation risk bystander collisions, especially around children, older adults, or mobility-impaired individuals. \emph{RoboLINE} uses bounded root steps ($\le 0.20$\,m, $\le 0.25$\,rad), contact-penalized post-training, and causal-depth safe FMM fallback; hardware deployment should pair certified balance controllers, LiDAR/bumper emergency stops, and human oversight.

\end{document}